\pdfoutput=1
\documentclass[10pt,twocolumn,letterpaper]{article}
\usepackage[T1]{fontenc} 
\usepackage[pagenumbers]{cvpr}

\newcommand{\method}{Ocula}
\newcommand{\papersubtitle}{Active Sparse Perception Makes Better Visual Encoders}

\newcommand{\papertitle}{\method{}: \papersubtitle}

\expandafter\hyphenation\expandafter{\method}

\AtEndPreamble{%
  \crefname{figure}{Fig.}{Figs.}%
  \Crefname{figure}{Fig.}{Figs.}%
  \crefname{appendix}{Appendix}{Appendices}%
  \Crefname{appendix}{Appendix}{Appendices}%
  \crefname{subappendix}{Appendix}{Appendices}%
  \Crefname{subappendix}{Appendix}{Appendices}%
}
\usepackage{tabularx}
\usepackage{colortbl}
\definecolor{gazerow}{HTML}{EFEFEF}

\makeatletter
\patchcmd{\@maketitle}{\iftoggle{cvprrebuttal}{\vspace*{-.3in}}{\vskip .375in}}{\vskip .12in}{}{\PackageWarning{preamble}{Failed to patch maketitle}}
\patchcmd{\abstract}{\vspace*{12pt}}{\vspace*{7pt}}{}{\PackageWarning{preamble}{Failed to patch abstract}}
\patchcmd{\endabstract}{\vspace*{12pt}}{\vspace*{4pt}}{}{\PackageWarning{preamble}{Failed to patch endabstract}}
\makeatother

\newcommand{\blfootnote}[1]{%
  \begingroup
  \renewcommand\thefootnote{}\footnote{#1}%
  \addtocounter{footnote}{-1}%
  \endgroup
}

\newcommand{\runinheading}[1]{%
  \noindent\textbf{#1}\nobreak\hspace{\fontdimen2\font}\ignorespaces}

\usepackage{xfp} 
\definecolor{deltapos}{HTML}{2D765E}
\definecolor{deltaneg}{HTML}{A74A35}
\newcommand{\tabhead}[1]{\begin{tabular}[b]{@{}c@{}}#1\end{tabular}}
\newlength{\tilewidth}
\newcommand{\deltasat}{5}
\newcommand{\dunit}[2]{\makebox[\tilewidth]{\hspace{1.8pt}#1\hfill{\fontsize{6}{7}\selectfont#2}\hspace{1.8pt}}}
\newcommand{\dtile}[4]{
  \edef\deltashade{\fpeval{round(6+36*min(#2,1),1)}}%
  \rlap{\textcolor{#1!\deltashade!white}{\rule[-1.85pt]{\tilewidth}{8.5pt}}}\dunit{#3}{\color{#1!60!black}#4}}
\newcommand{\dpos}[2]{\dtile{deltapos}{#2/\deltasat}{#1}{--#2\phantom{$^{*}$}}}

\newcommand{\dneg}[2]{\dtile{deltaneg}{#2/\deltasat}{#1}{+#2\phantom{$^{*}$}}}

\newcommand{\dzero}[1]{\dunit{#1}{0.00\phantom{$^{*}$}}}
\newcommand{\dnone}[1]{\dunit{#1}{}}
\newcommand{\rpos}[2]{\dunit{#1}{\color{deltapos}#2$\times$}}
\newcommand{\rneg}[2]{\dunit{#1}{\color{deltaneg}#2$\times$}}
\newcommand{\rzero}[2]{\dunit{#1}{#2$\times$}}

\definecolor{cvprblue}{rgb}{0.21,0.49,0.74}
\usepackage[pagebackref,breaklinks,colorlinks,allcolors=cvprblue,hypertexnames=false]{hyperref}
\title{\papertitle}
\author{%
  \\[-21pt]
  {\fontsize{11.5}{13.5}\selectfont
    Bixing Wu$^{1*}$\hspace{1.05em}%
    Chenghan Yang$^{2*}$\hspace{1.05em}%
    Lihe Yang$^{3}$\hspace{1.05em}%
    Yujia Zhang$^{3}$\hspace{1.05em}%
    Xiaoyang Wu$^{3\dagger}$\hspace{1.05em}%
    Hengshuang Zhao$^{3\ddagger}$}\\[4pt]
  {\normalsize
    $^{1}$\,Zhejiang University\qquad
    $^{2}$\,Tsinghua University\qquad
    $^{3}$\,The University of Hong Kong}%
}

\hypersetup{
  pdfauthor={Bixing Wu, Chenghan Yang, Lihe Yang, Yujia Zhang, Xiaoyang Wu, Hengshuang Zhao},
  pdftitle={\papertitle},
}

\makeatletter
\g@addto@macro\@maketitle{\vspace{-20pt}
\begin{minipage}{\textwidth}
\centering
\includegraphics[width=\textwidth]{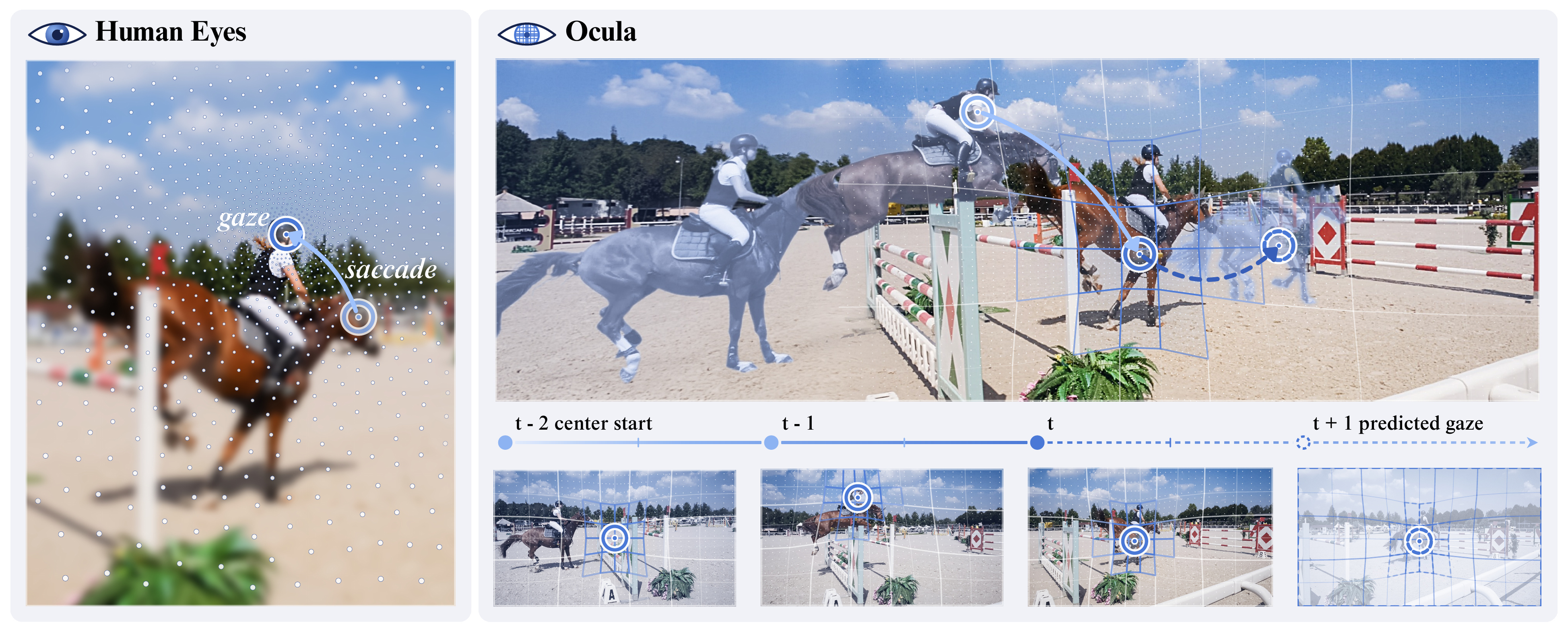}
\captionof{figure}{\textbf{Active sparse perception.}
\method{} uses its own sparse observations to decide where to look next.
Gaze-guided foveated sampling allocates spatial resolution before encoding, preserving fine detail near the predicted gaze and coarse context across the full frame.}
\label{fig:intro}
\end{minipage}
\vspace{3pt}
}
\makeatother

\begin{document}
\maketitle
\blfootnote{$^{*}$Equal contribution.\quad $^{\dagger}$Project lead.\quad $^{\ddagger}$Corresponding author.}

\begin{abstract}
Human vision builds a rich understanding of the world by gathering detail as we direct our gaze over time. Yet typical visual encoders that process video as uniform dense grids must trade off spatial resolution, sampling frequency, and temporal span. We explore active sparse perception, in which a visual encoder uses its own sparse observations to guide spatial sampling of the next input. Our prototype, \method{}, implements this principle through learned gaze. This gaze-guided foveated sampling preserves fine detail near the gaze and coarse coverage of the full frame under a fixed patch budget. The encoder's visual outputs form a question-independent representation reused across subsequent queries. At matched input-patch and LLM visual-token budgets, \method{} outperforms sparse uniform encoding on six of eight video QA benchmarks. On Perception Test, it scores 68.53\% versus 69.05\% for dense uniform encoding, with about 75\% fewer input patches and LLM visual tokens. Together, these results support active sparse perception as a design principle: learned gaze helps visual encoders retain useful evidence for downstream understanding. Our project page is available at \href{https://ocula-asp.github.io/}{https://ocula-asp.github.io/}.
\end{abstract}

\section{Introduction}
\label{sec:intro}

Video understanding requires evidence at different spatial scales. For example, a coarse view can show the horse jumping over an obstacle in \cref{fig:intro}, while discerning the rider's posture may require finer detail. The regions that benefit from finer sampling can change as the scene unfolds. Uniform patch grids distribute samples evenly: increasing their density to resolve a small region raises the encoding cost for the entire frame. Under a limited visual budget, preserving local detail therefore competes with observing more frequently or covering a longer temporal span.

Pruning visual tokens after encoding shortens the input to the language model but leaves the cost of dense visual processing unchanged~\cite{alvar2025divprune,lin2026vcast}. Input selection can act earlier, using codec signals~\cite{tang2026onevision} or a lightweight selector that inspects the frame being compressed~\cite{shi2026autogaze}. Observed motion and interactions can provide cues about where finer sampling will be useful next. This suggests using the visual encoder's own observations to guide spatial sampling of subsequent inputs.

We formulate \emph{active sparse perception} as the problem of using the encoder's own sparse observations to allocate spatial resolution in the next input. The policy must rely on accumulated evidence whose spatial detail is limited by its own earlier sampling choices. We study this problem with a fixed patch budget per observation, predefined observation times, and no access to downstream questions during acquisition. The encoder must therefore gather evidence that can support different questions about the same video.

Human foveal vision suggests a way to control this spatial allocation. Building on learned visual attention~\cite{mnih2014recurrent,wang2021adaptive} and foveated input interfaces~\cite{blauch2026fovi}, we use \emph{gaze} to denote a model-generated location in the source image around which fine sampling is concentrated. As illustrated in \cref{fig:intro}, shifting gaze redistributes fine sampling, while coarse peripheral coverage preserves context for subsequent decisions.

\method{} implements this formulation with gaze-guided foveated sampling that nonuniformly resamples the full frame onto a regular input grid before encoding. A lightweight recurrent predictor combines intermediate features from the same encoder pass with its memory to select the next gaze point. The visual outputs from successive passes form a representation reused for all questions about the clip. After the visual encoder is adapted to warped inputs, the predictor is trained on ranked gaze targets from an offline vision-language teacher.

We evaluate \method{} on eight video question-answering benchmarks. At the same nominal LLM visual-token budget, it outperforms all evaluated token pruning methods on four benchmarks while using 75.5\% fewer visual FLOPs. With the encoder, warp, patch budget, and frame schedule fixed, learned gaze also improves over fixed central placement on all eight benchmarks. On Perception Test~\cite{patraucean2023perception}, it scores 68.53\% versus 69.05\% for dense uniform encoding, with about 75\% fewer input patches and LLM visual tokens. With learned gaze guiding input acquisition, \method{} illustrates how active sparse perception can make better visual encoders.

\section{Related Work}
\label{sec:related_work}

\runinheading{Gaze-guided perception.}
Human gaze can guide visual understanding as an external cue or supervise a model's observation policy.
In egocentric video, recorded fixations convey user attention through prompting~\cite{peng2025egogazevqa} or modulation of language-model hidden states~\cite{pham2026gazeqwen}.
For image question answering, GazeVLM~\cite{chen2025eyegaze} selects regional crops from supplied gaze traces before visual encoding.
Gaze recordings also supervise autonomous observation: Look, Focus, Act~\cite{chuang2026look} learns fixation prediction from eye-tracked robot demonstrations to guide foveated perception.
Task objectives offer another training signal: recognition guides learned attention policies~\cite{mnih2014recurrent,wang2021adaptive}, while Eye, Robot~\cite{kerr2025eyerobot} rewards gaze choices according to how closely predicted arm motions match demonstrations.
Once a location is specified, foveated tokenization and retinal interfaces concentrate spatial resolution around it while retaining coarse peripheral context~\cite{schmidt2025segment,blauch2026fovi}.
Gaze can thus guide visual interpretation or control the spatial detail acquired by the encoder.

\runinheading{Visual token reduction.}
Visual token reduction selects or aggregates tokens according to their relevance and redundancy.
Between the visual encoder and the language model, LLaVA-PruMerge~\cite{shang2025prumerge} and VisionZip~\cite{yang2025visionzip} combine attention-based selection with similarity-based aggregation.
DivPrune~\cite{alvar2025divprune} instead selects for feature diversity, favoring subsets with a large minimum pairwise feature distance.
For video, EVS~\cite{bagrov2025evs} identifies temporal redundancy from changes at corresponding spatial locations in consecutive frames, measured in RGB or feature space, while V-CAST~\cite{lin2026vcast} uses the curvature of a frame-level feature trajectory to allocate a token budget across frames.
FastV~\cite{chen2025fastv} and SparseVLM~\cite{zhang2025sparsevlm} prune visual tokens within the language model using its attention scores.
QuietPrune~\cite{gao2026quietprune} applies text-guided pruning within the visual encoder, reducing the sequence processed by later visual layers.
Pruning after visual encoding reduces subsequent language-model computation, but leaves the visual encoding cost unchanged.

\runinheading{Efficient visual encoding.}
Compact visual representations can be formed through learned query bottlenecks~\cite{alayrac2022flamingo,li2023blip2}, spatial and temporal feature aggregation~\cite{liu2025nvila}, or training for adjustable output token counts~\cite{cai2025matryoshka,heinrich2026radio1d}.
Input selection additionally controls which spatial samples enter the encoder.
CanViT~\cite{berreby2026canvit} integrates glimpses of a static scene into a spatial canvas that conditions encoding and can guide subsequent glimpse selection.
In its dense video-codec mode, OneVision-Encoder~\cite{tang2026onevision} retains all I-frame patches and selects decoded RGB patches from P-frames using motion and residual signals.
AutoGaze~\cite{shi2026autogaze} learns autoregressive multiscale patch selection with a video reconstruction objective, using a separate lightweight encoder's features of current and past frames and prior patch selections.
Both derive selection cues from the frame whose patches they retain.

We study active sparse perception, in which the visual encoder's own sparse observations guide spatial sampling of subsequent inputs.
Earlier sampling choices therefore constrain the spatial detail available to guide future acquisition.
In \method{}, gaze-guided foveated sampling preserves fine detail near the gaze while retaining coarse full-frame coverage under a fixed patch budget.
The same encoder passes provide feedback for future sampling and produce a question-independent visual representation reused across queries.

\section{Method}
\label{sec:method}
\begin{figure*}[!t]
\centering
\includegraphics[width=\textwidth]{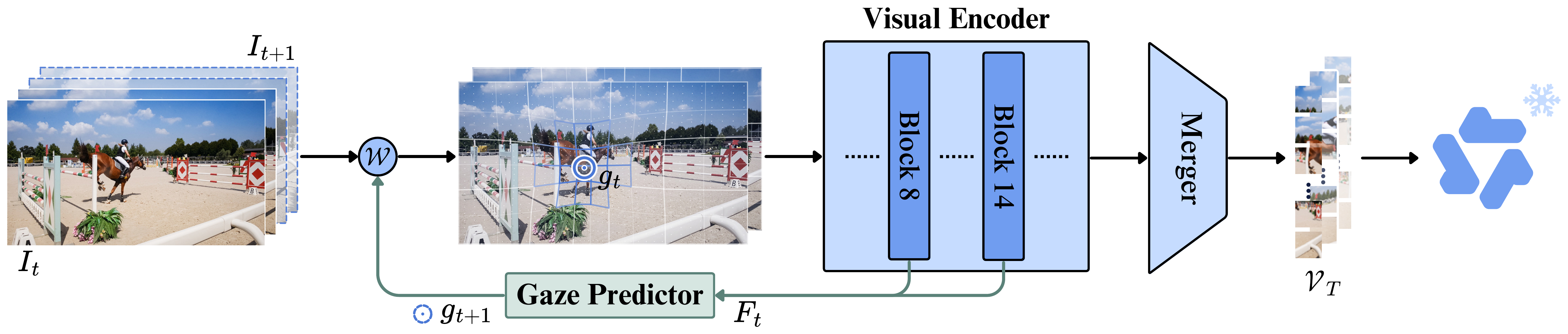}
\caption{\textbf{\method{} inference pipeline.} The warp $\mathcal W$ redistributes a fixed patch budget around the gaze point $g_t$; the overlaid grid shows the layout in source coordinates. One encoder pass supplies features $F_t$ to predict $g_{t+1}$ and visual outputs for the video representation $\mathcal V_T$, reused across questions by the frozen language model. The feedback path controls sampling of the next observation $I_{t+1}$.}
\label{fig:pipeline}
\end{figure*}

\method{} learns where to allocate spatial resolution under a fixed patch budget per observation. As shown in \cref{fig:pipeline}, a warp implements foveated sampling by redistributing samples around the current gaze point before encoding, and a recurrent gaze predictor uses the acquired evidence to predict the next gaze point. A single encoder pass supplies intermediate features for gaze prediction and visual outputs that form a video representation reused across subsequent questions.

\subsection{Active sparse perception}
\label{sec:method_overview}

\runinheading{Acquisition loop.}
We index acquisition steps by $t$. To match the temporal input format of the Qwen3-VL-8B-Instruct visual encoder~\cite{bai2025qwen3}, each observation consists of two temporally ordered video frames, denoted by $I_t=(I_{t,1},I_{t,2})$. Before spatial sampling, we set a gaze point $g_t\in[0,1]^2$ in normalized source-image coordinates for both frames. The warp $\mathcal W$ applies the same sampling layout to both frames, yielding the warped pair $\widetilde{I}_t=\mathcal W(I_t;g_t)$. Once both frames are available, we encode the warped pair in a single pass, then predict the next gaze point and update the predictor state:
\begin{equation}
\begin{aligned}
  (F_t,Z_t)&=\operatorname{Enc}_\theta(\widetilde{I}_t),\\
  (g_{t+1},s_t)&=P_\vartheta(F_t,\Gamma_t,s_{t-1}).
\end{aligned}
\label{eq:acquisition}
\end{equation}
The visual encoder $\operatorname{Enc}_\theta$ produces intermediate features $F_t$ for gaze prediction and visual outputs $Z_t$ for the video representation. The recurrent gaze predictor $P_\vartheta$ combines $F_t$ and the previous state $s_{t-1}$ with a context $\Gamma_t$ containing the current gaze point, source geometry, and timing information. Its updated state $s_t$ comprises memory slots $M_t$, a gaze-history map, and the most recent action. Within an episode, the predicted gaze point $g_{t+1}$ determines the sampling layout for the next observation $I_{t+1}$.

\runinheading{Video representation.}
Acquisition is independent of subsequent questions. For a clip with $T$ observations, we retain the visual outputs $\{Z_t\}_{t=1}^{T}$, their source-image positions, and their timestamps as the video representation $\mathcal V_T$. The frozen language model uses this same representation for every question about the clip. Each $Z_t$ includes the main stream after spatial merging and the auxiliary DeepStack streams. The latter are omitted from \cref{fig:pipeline} for clarity.

Frame pairs follow a predefined schedule. We divide the observation sequence into episodes, each starting with a reset predictor state and a centered gaze point. Within an episode, the predictor uses observations acquired so far to select the next gaze point. We retain the visual outputs from every episode in $\mathcal V_T$.

\subsection{Gaze-guided spatial resampling}
\label{sec:method_sampling}

The warp $\mathcal W$ resamples each source frame onto a regular rectangular output grid. The gaze point controls where this grid samples the source image, allocating more samples near the gaze while retaining full-frame coverage. For a given frame shape and patch budget, the shared output grid contains $N$ spatial patches. The encoder embeds the two frames jointly to produce one token per spatial patch, and its $2\times2$ spatial merger yields $N/4$ visual tokens for the language model.

\begin{figure}[!htb]
\centering
\includegraphics[width=\columnwidth]{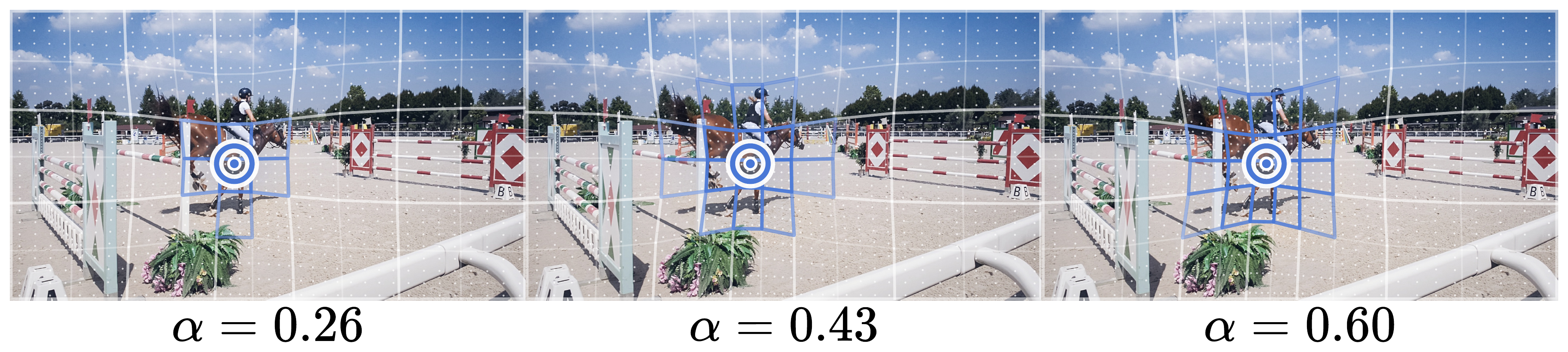}
\caption{\textbf{Effect of warp strength $\alpha$.} With the frame, gaze point, and patch budget fixed, grids and dots show patch boundaries and sampling locations in source coordinates. Increasing $\alpha$ from left to right concentrates samples near the gaze and coarsens peripheral sampling while retaining full-frame coverage.}
\label{fig:method_warp}
\end{figure}

\runinheading{Sampling density.}
Let $\Omega$ be the source-image domain. For a gaze point $g=g_t$, $\rho_g(p)>0$ denotes the sampling density at source position $p\in\Omega$, with unit spatial mean and a peak at the gaze location. In the continuous construction, each output patch $j\in\{1,\ldots,N\}$ maps to a source region $A_j(g)$; these regions partition $\Omega$ and carry equal sampling mass.
\begin{equation}
  \frac{1}{|\Omega|}\int_{A_j(g)}\rho_g(p)\,\mathrm{d}p=\frac{1}{N}.
  \label{eq:patch_mass}
\end{equation}
Equal mass gives smaller source footprints where the average density is higher, yielding finer sampling near the gaze and coarser sampling in the periphery.

We form $\rho_g$ from a uniform background and a Cauchy profile centered at the gaze point. As shown in \cref{fig:method_warp}, increasing the warp strength $\alpha$ concentrates samples near the gaze and coarsens the periphery at a fixed gaze point and budget. For a centered gaze point, $\alpha$ is the fraction of total sampling mass assigned to the Cauchy profile. For off-center gaze points, we compensate for boundary truncation to preserve unit mean and match the peak density of a centered gaze at the same $\alpha$.

\runinheading{Warp construction.}
We use a boundary-preserving Moser-type density flow~\cite{dacorogna1990partial} to map the regular patch grid to source coordinates, numerically approximating \cref{eq:patch_mass}. We bilinearly interpolate the mapped patch-corner coordinates to obtain the source sampling position of each output pixel, then resample the frame with antialiasing adapted to each pixel's local source footprint. We preserve the encoder's original positional encoding on the regular output grid, while retaining source geometry for gaze prediction and source positions for spatial indexing in the language model. Density normalization and numerical details are given in \cref{sec:app_sampling}.

\subsection{Gaze predictor}
\label{sec:method_predictor}

Under gaze-guided resampling, the same output patch index can correspond to different source-image locations and spatial extents. The gaze predictor therefore augments visual features with embeddings of normalized source position $x$, the logarithms of normalized width and height, and gaze-relative displacement $x-g_t$. As shown in \cref{fig:pipeline}, we concatenate corresponding patch features from blocks 14 and 8 (zero-indexed) of the visual encoder along the channel dimension to form $F_t$. We average features within each $2\times2$ spatial group to obtain $\bar F_t$ for the memory branch, while retaining the unmerged $F_t$ for patch-level localization.

\begin{figure}[!htb]
\centering
\includegraphics[width=\columnwidth]{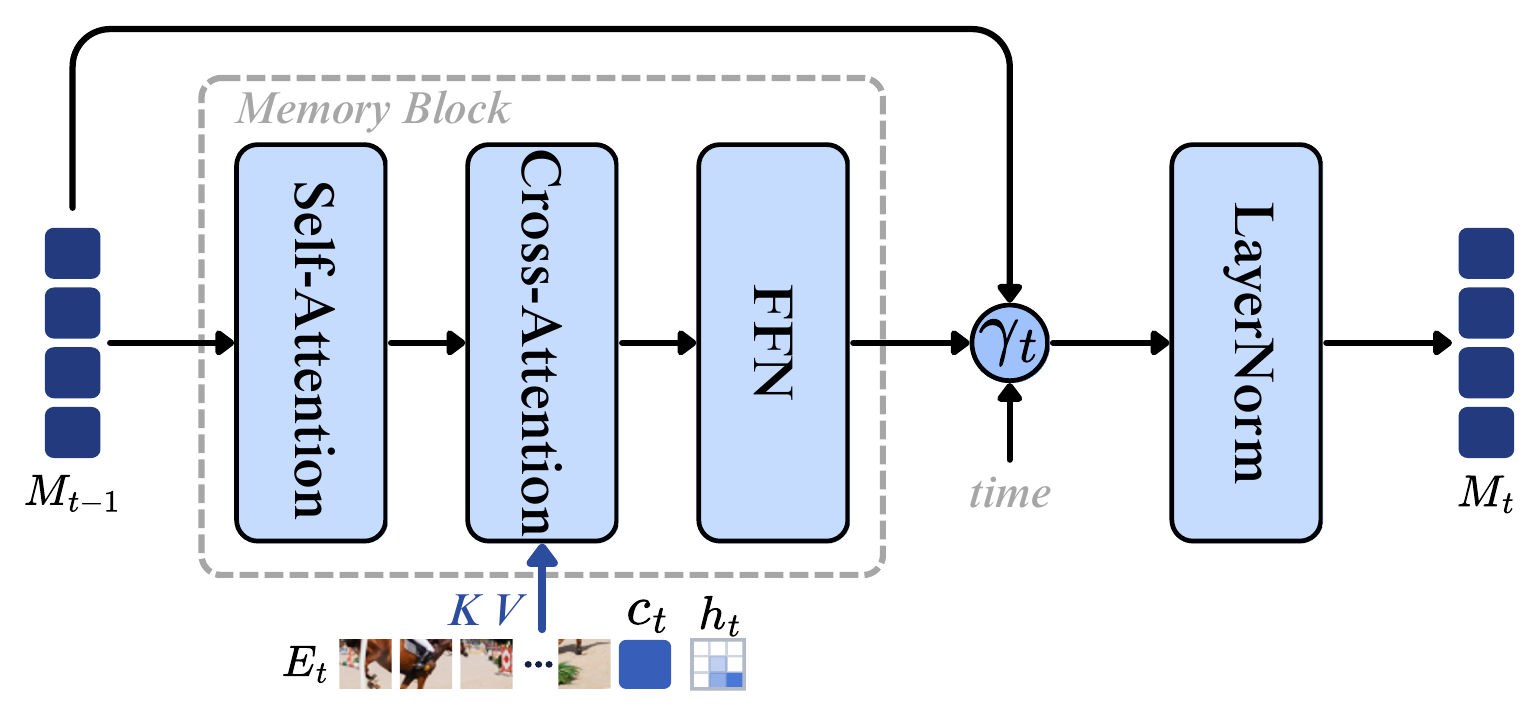}
\caption{\textbf{Recurrent memory update.} Memory slots $M_{t-1}$ read current evidence $E_t$ to form a candidate state. A time-conditioned gate $\gamma_t$ controls each slot's update to $M_t$.}
\label{fig:memory}
\end{figure}

\runinheading{Recurrent memory.}
Inspired by information retention across saccades~\cite{kong2021transsaccadic}, our predictor maintains a fixed number of recurrent memory slots to accumulate evidence across observations. We normalize and project the pooled features $\bar F_t$, add geometric embeddings, and append context tokens $c_t$ and $h_t$ to form the evidence sequence $E_t$. Here, $c_t$ encodes the preceding and expected observation intervals, elapsed time since the episode reset, and the action used to acquire the current observation, while $h_t$ embeds the decaying gaze-history map. As illustrated in \cref{fig:memory}, the memory slots attend to $E_t$ to form a candidate state. A learned time-conditioned gate $\gamma_t$ blends this candidate with $M_{t-1}$ separately for each slot; layer normalization then produces $M_t$.

\begin{figure}[!htb]
\centering
\includegraphics[width=\columnwidth]{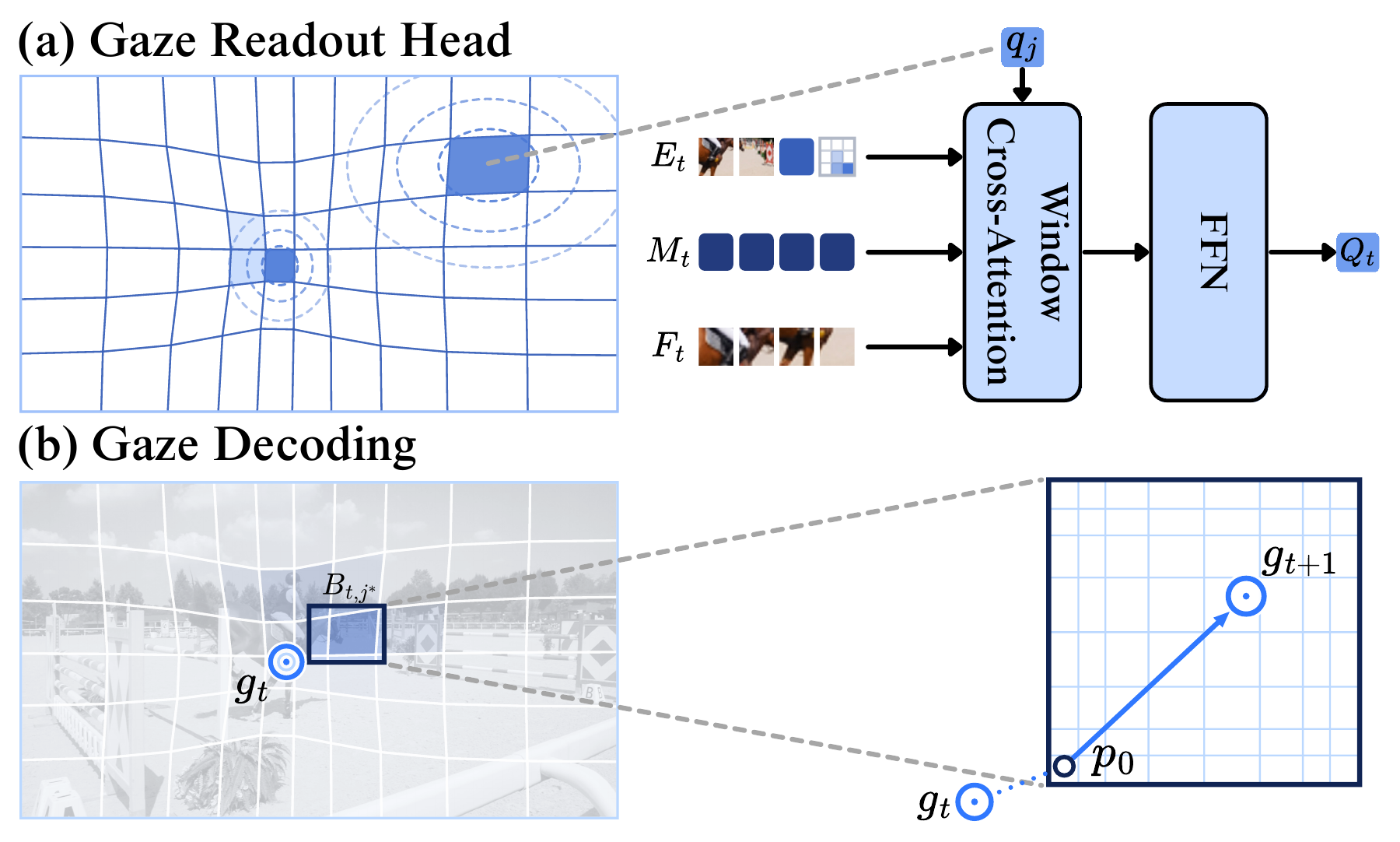}
\caption{\textbf{Gaze readout and decoding.} \textit{(a) Gaze readout head.} Patch queries read visual evidence and recurrent memory. Dashed contours illustrate the soft Gaussian attention bias, scaled by each query patch's source extent. \textit{(b) Gaze decoding.} The dark rectangle marks the selected patch's axis-aligned source box $B_{t,j^*}$, enlarged on the right. The source-space anchor $p_0=\ell+w\odot\operatorname{sigmoid}(b)$ is the current gaze clipped to the box interior; \cref{eq:executed_gaze} gives $g_{t+1}$. Subscripts on $\ell$, $w$, and $b$ are omitted.}
\label{fig:readout}
\end{figure}

\runinheading{Gaze readout head.}
As illustrated in \cref{fig:readout}a, we initialize one query $q_j$ per unmerged patch from its visual and geometric embeddings and the gaze-history value sampled at its source position. The queries attend to all keys in $E_t$, $M_t$, and the embedded unmerged patch features through cross-attention with a soft spatial window. A Gaussian bias on visual attention logits favors keys near each query in source-image coordinates, with distances normalized by the query patch's width and height. The bias applies to both pooled and unmerged visual keys; memory slots and context tokens receive no spatial bias. The resulting $Q_t$ contains one readout vector per patch for gaze decoding.

\runinheading{Gaze decoding.}
The predictor selects a source box and predicts a continuous gaze point within it, as illustrated schematically in \cref{fig:readout}b. For each unmerged patch $j$, we construct an axis-aligned box $B_{t,j}$ enclosing its sampled source locations. These boxes may overlap and are distinct from the continuous sampling regions $A_j(g_t)$. A shared linear layer maps each patch's readout vector in $Q_t$ to a routing logit $a_{t,j}$ and a two-dimensional logit-space offset $\delta_{t,j}$. Let $\ell_{t,j}$ and $w_{t,j}$ denote the box's top-left corner and side lengths in normalized source-image coordinates. To obtain the anchor $b_{t,j}$, we express the current gaze point $g_t$ in box-relative coordinates, clip them to the interior, and apply the coordinate-wise logit. Greedy decoding selects the highest-scoring box and maps its anchored prediction back to source coordinates:
\begin{equation}
\begin{aligned}
  j^*&=\arg\max_j a_{t,j},\\
  g_{t+1}&=\ell_{t,j^*}+w_{t,j^*}\odot
  \operatorname{sigmoid}(b_{t,j^*}+\delta_{t,j^*}).
\end{aligned}
\label{eq:executed_gaze}
\end{equation}
A zero offset preserves the current gaze point when clipping leaves its coordinates unchanged within the selected box. Routing to a distant box permits a longer saccade in the same step. Source-box construction, coordinate clipping, and architecture details are given in \cref{sec:app_predictor}.

\subsection{Gaze supervision and training}
\label{sec:method_supervision}
\label{sec:method_training}

\runinheading{Teacher annotations.}
Human gaze recordings offer a natural source of supervision~\cite{projectariaeyegaze}, but collecting synchronized recordings at the scale and diversity of our video corpus exceeds this study's resources. We therefore supervise the gaze predictor with ranked targets for the next observation, generated by GPT-6.1-Sol as an offline vision-language teacher. At inference, the predictor selects gaze points using the views acquired through its own sampling process.

The teacher receives recent higher-resolution full-frame references through the second frame of the current pair, together with a uniformly downsampled view of that frame. The next pair's timestamps specify the prediction horizon; no future pixels are provided. The teacher ranks source locations by the additional detail finer sampling could reveal and whether the corresponding region is likely to remain locatable at the next observation. For example, a coarse view may reveal an interaction while leaving hand--object contact ambiguous. The teacher receives neither downstream questions nor the predictor's acquired views, memory, or gaze history.

\runinheading{Ranked supervision.}
Several locations may provide useful evidence for the next observation, so we retain the distinct teacher targets $\{y_i\}$ as alternatives for its shared gaze point. Each target specifies a normalized source-image location at the first frame of the next pair. We give each target a normalized reciprocal-rank weight $\omega_i$ and assign it to exactly one source box $B_{t,j}$ in the current sampling layout. Let $\mathcal I_j$ index the targets assigned to box $j$, and let $\eta_j=\sum_{i\in\mathcal I_j}\omega_i$ denote their total weight. These weights supervise the routing probabilities $\pi_j=\operatorname{softmax}(a_t)_j$.

For within-box localization, we express each target in its assigned box's local coordinates, clip these coordinates to the interior, and apply the coordinate-wise logit to obtain $z_i$. Each box predicts a single diagonal Gaussian density $\phi_j$ in logit space, with mean $b_{t,j}+\delta_{t,j}$ and two standard deviations supplied by a separate linear layer. The per-decision loss is
\begin{equation}
\begin{aligned}
  \mathcal L_{\mathrm{gaze},t}={}&-\sum_j\eta_j\log\pi_j\\
  &-\sum_{j:\eta_j>0}\eta_j\log\!\left(
    \sum_{i\in\mathcal I_j}\frac{\omega_i}{\eta_j}\phi_j(z_i)
  \right).
\end{aligned}
\label{eq:ranked_gaze_loss}
\end{equation}
The first term matches routing probabilities to the total target weight in each box. Within each occupied box, the coordinate term takes the negative log of the weighted average density at its target logits, rather than regressing to the average of their coordinates. Inference follows the greedy decoder in \cref{eq:executed_gaze}. Target assignment, tied ranks, and loss normalization are detailed in \cref{sec:app_supervision}.

\runinheading{Training procedure.}
The warp changes both the encoder input and the evidence available to the gaze predictor. We train the Qwen3-VL-8B-Instruct~\cite{bai2025qwen3} visual encoder and the gaze predictor in two stages, keeping the language model frozen. First, we adapt the visual encoder using LoRA~\cite{hu2022lora} and video question answering. Training views are generated at two warp strengths using stored trajectories from a preliminary gaze predictor or randomly sampled gaze points.

We then freeze the visual encoder and optimize the recurrent gaze predictor with \cref{eq:ranked_gaze_loss}. During training, we mix teacher-forced gaze points sampled from the ranked targets with greedy predictions, gradually reducing the teacher-forcing probability to zero. Each episode begins with a centered gaze point and a reset predictor state. Once teacher forcing reaches zero, the predictor chooses all subsequent gaze points and continues supervised training on the observations induced by its own sampling decisions.

Optimization schedules and implementation details are provided in \cref{sec:app_training}.

\section{Experiments}
\label{sec:experiments}
\begin{table*}[!t]
\caption{\textbf{Video QA accuracy (\%).} Small numbers give baseline minus \method{} in percentage points. Bold marks the best 1$\times$ accuracy. AutoGaze and OneVision patch counts are normalized to the nominal 1$\times$ LLM visual token budget per frame pair.}
\label{tab:exp_main}
\centering
\begingroup
\footnotesize
\setlength{\tabcolsep}{1.45pt}
\setlength{\tilewidth}{44.5pt}
\newcommand{\colhead}[1]{{\fontsize{6.5}{8.0}\selectfont#1}}
\renewcommand{\arraystretch}{1.15}
\begin{tabular}{lcc>{\hspace{3.0pt}}ccc>{\hspace{3.0pt}}ccc>{\hspace{3.0pt}}cc}
\toprule
\rlap{Method}\hphantom{\tabhead{Dense Uniform\\Average Pooling\\Medoid Selection\\Random Drop\\EVS~\cite{bagrov2025evs}\\DivPrune~\cite{alvar2025divprune}\\V-CAST~\cite{lin2026vcast}\\AutoGaze~\cite{shi2026autogaze}\\OneVision~\cite{tang2026onevision}\\\method{} (Ours)\\Uniform\\Center\\Random}} & \multicolumn{2}{c}{Visual budget} & \multicolumn{3}{>{\hspace{3.0pt}}c}{Visual perception~$\uparrow$} & \multicolumn{3}{>{\hspace{3.0pt}}c}{Motion \& temporal reasoning~$\uparrow$} & \multicolumn{2}{>{\hspace{3.0pt}}c}{General video QA~$\uparrow$}\\
\cmidrule(lr){2-3}\cmidrule(l{4.45pt}r{1.45pt}){4-6}\cmidrule(l{4.45pt}r{1.45pt}){7-9}\cmidrule(l{4.45pt}r{1.45pt}){10-11}
 & \colhead{Patches} & \colhead{Tokens} & \colhead{HRVideoBench} & \colhead{MME-VideoOCR} & \colhead{Perception Test} & \colhead{TOMATO} & \colhead{MotionBench} & \colhead{TempCompass} & \colhead{NExT-QA} & \colhead{Video-MME}\\
\midrule
\textcolor{black!50}{Dense Uniform} & \textcolor{black!50}{\makebox[2em][r]{256}} & \textcolor{black!50}{4$\times$} & \dnone{\textcolor{black!50}{51.50}} & \dnone{\textcolor{black!50}{56.32}} & \dnone{\textcolor{black!50}{69.05}} & \dnone{\textcolor{black!50}{33.56}} & \dnone{\textcolor{black!50}{57.75}} & \dnone{\textcolor{black!50}{72.59}} & \dnone{\textcolor{black!50}{81.78}} & \dnone{\textcolor{black!50}{68.26}}\\
\multicolumn{11}{l}{\textit{Token pruning}}\\
Average Pooling & \makebox[2em][r]{256} & 1$\times$ & \dpos{48.50}{2.00} & \dpos{46.98}{2.34} & \dpos{62.89}{5.63} & \dpos{30.39}{4.18} & \dpos{53.12}{3.34} & \dneg{\textbf{71.39}}{1.14} & \dpos{78.58}{1.51} & \dneg{62.96}{0.67}\\
Medoid Selection & \makebox[2em][r]{256} & 1$\times$ & \dzero{50.50} & \dneg{49.93}{0.62} & \dpos{66.18}{2.35} & \dpos{31.20}{3.37} & \dpos{55.14}{1.32} & \dneg{70.70}{0.44} & \dpos{79.75}{0.34} & \dneg{63.96}{1.67}\\
Random Drop & \makebox[2em][r]{256} & 1$\times$ & \dneg{51.50}{1.00} & \dneg{49.66}{0.34} & \dpos{66.93}{1.59} & \dpos{29.51}{5.05} & \dpos{53.95}{2.51} & \dpos{69.18}{1.08} & \dpos{79.51}{0.58} & \dneg{64.15}{1.85}\\
EVS~\cite{bagrov2025evs} & \makebox[2em][r]{256} & 1$\times$ & \dneg{52.50}{2.00} & \dneg{\textbf{53.02}}{3.71} & \dpos{66.54}{1.99} & \dpos{30.12}{4.45} & \dpos{54.42}{2.04} & \dpos{69.11}{1.14} & \dpos{79.34}{0.75} & \dneg{\textbf{66.19}}{3.89}\\
DivPrune~\cite{alvar2025divprune} & \makebox[2em][r]{256} & 1$\times$ & \dneg{53.00}{2.50} & \dneg{50.55}{1.24} & \dpos{66.51}{2.02} & \dpos{30.80}{3.77} & \dpos{55.07}{1.39} & \dpos{69.18}{1.08} & \dpos{79.57}{0.53} & \dneg{65.48}{3.19}\\
V-CAST~\cite{lin2026vcast} & \makebox[2em][r]{256} & 1$\times$ & \dneg{\textbf{53.50}}{3.00} & \dneg{49.73}{0.41} & \dpos{66.83}{1.69} & \dpos{30.73}{3.84} & \dpos{54.54}{1.92} & \dpos{69.81}{0.44} & \dpos{79.17}{0.92} & \dneg{64.33}{2.04}\\
\arrayrulecolor{black!30}\midrule\arrayrulecolor{black}
\multicolumn{11}{l}{\textit{Patch selection}}\\
AutoGaze~\cite{shi2026autogaze} & \makebox[2em][r]{144} & 1$\times$ & \dpos{49.50}{1.00} & \dpos{43.20}{6.11} & \dpos{58.06}{10.46} & \dpos{25.00}{9.57} & \dpos{48.34}{8.12} & \dpos{58.42}{11.84} & \dpos{76.33}{3.76} & \dpos{53.85}{8.44}\\
OneVision~\cite{tang2026onevision} & \makebox[2em][r]{64} & 1$\times$ & \dpos{48.00}{2.50} & \dpos{44.51}{4.81} & \dpos{60.31}{8.22} & \dpos{28.37}{6.20} & \dpos{52.65}{3.81} & \dpos{69.30}{0.95} & \dpos{79.26}{0.83} & \dpos{58.96}{3.33}\\
\arrayrulecolor{black!30}\midrule\arrayrulecolor{black}
\rowcolor{gazerow}
\method{} (Ours) & \makebox[2em][r]{64} & 1$\times$ & \dnone{50.50} & \dnone{49.31} & \dnone{\textbf{68.53}} & \dnone{\textbf{34.57}} & \dnone{\textbf{56.46}} & \dnone{70.25} & \dnone{\textbf{80.09}} & \dnone{62.30}\\
\bottomrule
\end{tabular}
\endgroup
\end{table*}

\begin{table*}[!t]
\caption{\textbf{Video QA accuracy (\%).} Gaze placement at a fixed visual budget.}
\label{tab:exp_placement}
\centering
\begingroup
\footnotesize
\setlength{\tabcolsep}{1.45pt}
\setlength{\tilewidth}{44.5pt}
\newcommand{\colhead}[1]{{\fontsize{6.5}{8.0}\selectfont#1}}
\renewcommand{\arraystretch}{1.15}
\begin{tabular}{lcc>{\hspace{3.0pt}}ccc>{\hspace{3.0pt}}ccc>{\hspace{3.0pt}}cc}
\toprule
\rlap{Method}\hphantom{\tabhead{Dense Uniform\\Average Pooling\\Medoid Selection\\Random Drop\\EVS~\cite{bagrov2025evs}\\DivPrune~\cite{alvar2025divprune}\\V-CAST~\cite{lin2026vcast}\\AutoGaze~\cite{shi2026autogaze}\\OneVision~\cite{tang2026onevision}\\\method{} (Ours)\\Uniform\\Center\\Random}} & \multicolumn{2}{c}{Visual budget} & \multicolumn{3}{>{\hspace{3.0pt}}c}{Visual perception~$\uparrow$} & \multicolumn{3}{>{\hspace{3.0pt}}c}{Motion \& temporal reasoning~$\uparrow$} & \multicolumn{2}{>{\hspace{3.0pt}}c}{General video QA~$\uparrow$}\\
\cmidrule(lr){2-3}\cmidrule(l{4.45pt}r{1.45pt}){4-6}\cmidrule(l{4.45pt}r{1.45pt}){7-9}\cmidrule(l{4.45pt}r{1.45pt}){10-11}
 & \colhead{Patches} & \colhead{Tokens} & \colhead{HRVideoBench} & \colhead{MME-VideoOCR} & \colhead{Perception Test} & \colhead{TOMATO} & \colhead{MotionBench} & \colhead{TempCompass} & \colhead{NExT-QA} & \colhead{Video-MME}\\
\midrule
Uniform & \makebox[2em][r]{64} & 1$\times$ & \dneg{\textbf{51.00}}{0.50} & \dpos{45.47}{3.85} & \dpos{62.22}{6.31} & \dpos{30.59}{3.98} & \dpos{53.02}{3.44} & \dpos{69.75}{0.51} & \dpos{76.93}{3.16} & \dneg{\textbf{62.44}}{0.15}\\
Center & \makebox[2em][r]{64} & 1$\times$ & \dpos{49.00}{1.50} & \dpos{46.36}{2.95} & \dpos{66.79}{1.73} & \dpos{33.83}{0.74} & \dpos{55.64}{0.82} & \dpos{69.49}{0.76} & \dpos{79.16}{0.93} & \dpos{61.37}{0.93}\\
Random & \makebox[2em][r]{64} & 1$\times$ & \dpos{48.00}{2.50} & \dpos{48.28}{1.03} & \dpos{66.78}{1.75} & \dpos{33.69}{0.88} & \dpos{55.76}{0.70} & \dneg{\textbf{70.76}}{0.51} & \dpos{79.19}{0.90} & \dpos{61.96}{0.33}\\
\arrayrulecolor{black!30}\midrule\arrayrulecolor{black}
\rowcolor{gazerow}
\method{} (Ours) & \makebox[2em][r]{64} & 1$\times$ & \dnone{50.50} & \dnone{\textbf{49.31}} & \dnone{\textbf{68.53}} & \dnone{\textbf{34.57}} & \dnone{\textbf{56.46}} & \dnone{70.25} & \dnone{\textbf{80.09}} & \dnone{62.30}\\
\bottomrule
\end{tabular}
\endgroup
\end{table*}

\subsection{Experimental setup}
\label{sec:exp_setup}
\runinheading{Benchmarks and protocol.}
We evaluate \method{} on eight video question-answering benchmarks spanning visual perception~\cite{ren2025vista,shi2025mmevideoocr,patraucean2023perception}, motion and temporal reasoning~\cite{shangguan2025tomato,hong2025motionbench,liu2024tempcompass}, and general video QA~\cite{xiao2021nextqa,fu2025videomme}. Our evaluation comprises 39,141 questions on 12,993 clips. Acquisition is question-independent: we acquire a video representation once per clip and reuse it for all subsequent questions. We report multiple-choice accuracy for each benchmark. Dataset splits and evaluation details are provided in \cref{sec:app_eval}.

\runinheading{Implementation.}
We use Qwen3-VL-8B-Instruct~\cite{bai2025qwen3} for the main experiments and report Qwen3-VL-4B-Instruct results in \cref{sec:app_4b}. We follow the two-stage training in \cref{sec:method_training}, keeping the language model frozen. Unless otherwise specified, we use a nominal budget of 64 input patches and 16 LLM visual tokens per frame pair, with warp strength $\alpha=0.43$. Frames are sampled at nominal 0.3\,s intervals and grouped into consecutive pairs, giving a nominal 0.6\,s observation interval. We retain at most 256 frames per clip, uniformly subsampling longer sequences across the full clip.

\runinheading{Comparisons.}
\textit{Center} and \textit{Random} share the visual encoder and warp of \method{} and replace only its gaze predictor. After the centered start of each episode, Center keeps the gaze point at the image center, while Random samples it uniformly over the frame. The other Qwen3-VL baselines use pretrained weights: \textit{Uniform} samples a uniform grid at the same budget, \textit{Dense Uniform} uses 256 patches and 64 tokens per pair, and token pruning reduces the dense encoded sequence to a nominal budget of 16 LLM visual tokens per pair.

We re-evaluate AutoGaze and OneVision with released weights and native patch-selection components, adapting acquisition settings to satisfy a per-video LLM visual-token cap set by \method{}. Configurations are selected on held-out development data and fixed across benchmarks, as detailed in \cref{sec:app_external}.

\subsection{Video question answering}
\label{sec:exp_main}
\runinheading{Benchmark performance.}
At the nominal 1$\times$ LLM visual-token budget, \method{} achieves the highest accuracy on Perception Test, TOMATO, MotionBench, and NExT-QA in \cref{tab:exp_main}. On Perception Test, it comes within about half a percentage point of Dense Uniform while using one quarter of the nominal patch and LLM visual-token budgets. On TOMATO, it exceeds the strongest token pruning baseline by 3.37 percentage points. These gains span object interactions, motion, and event reasoning, consistent with preserving local evidence as a scene unfolds.

Question-type results show how the gains vary across tasks. On Perception Test, \method{} improves explanatory accuracy by 11.99 percentage points over Uniform and also exceeds both placement controls. Its gains over Center and Random extend to counterfactual questions on Perception Test and to why, how, and before/after questions on NExT-QA. With the visual encoder and language model fixed in these placement comparisons, the improvements show that gaze selection can support scene and event reasoning through the observations it acquires.

On TempCompass, the small overall gain combines improved action recognition with reduced speed accuracy relative to Uniform. \method{} nevertheless outperforms Center and Random on both question types. Learned placement therefore helps at a fixed sparse budget in both cases, even though their outcomes relative to Uniform differ. \method{} outperforms Uniform on MME-VideoOCR but trails the best pruning baselines there and on HRVideoBench. Its gains are uneven across text tasks: cross-frame text understanding is unchanged relative to Uniform. Full question-type results are provided in \cref{sec:app_question_types}.

\runinheading{Contribution of gaze placement.}
To isolate the contribution of gaze placement, we compare \method{} with Center and Random using the same visual encoder, warp, visual budget, and frame schedule in \cref{tab:exp_placement}. Center tests persistent central magnification, while Random tests changing gaze locations without using visual evidence. \method{} scores higher than Center on all eight benchmarks and higher than Random on seven, with TempCompass the exception. On text grounding in MME-VideoOCR, it improves over these controls by 9.50 and 5.00 percentage points, respectively. These comparisons support using acquired visual evidence to guide subsequent gaze selection. Controlled comparisons with a separately trained Qwen3-VL-4B model also favor learned gaze, as reported in \cref{sec:app_4b,sec:app_observation}; predictor and warp-strength variants are ablated in \cref{sec:app_variants}.

\runinheading{Patch selection systems.}
Under the shared per-video LLM visual-token cap, \method{} achieves higher accuracy than AutoGaze and OneVision on all eight benchmarks in \cref{tab:exp_main}. This comparison evaluates complete systems with their respective backbones and acquisition pipelines.

\subsection{Computational cost and visual budget}
\label{sec:exp_efficiency}
\begin{table}[!t]
\caption{\textbf{Visual computation and latency.} Measured on an RTX 4090 in bfloat16 with batch size one, excluding video decoding. Patches, GFLOPs, Vision, and Selector are per frame pair. Vision includes sampling and encoding. Answer measures LLM prefill and option scoring per question, including clip-level selection where applicable. Small numbers give cost ratios to \method{}.}
\label{tab:exp_efficiency}
\centering
\begingroup
\footnotesize
\setlength{\tabcolsep}{3.0pt}
\newcommand{\colhead}[1]{{\fontsize{6.5}{8.0}\selectfont#1}}
\renewcommand{\arraystretch}{1.15}
\begin{tabular}{lc>{\setlength{\tilewidth}{41.0pt}}c>{\hspace{3.0pt}\setlength{\tilewidth}{37.0pt}}ccc}
\toprule
Method & \multicolumn{2}{c}{Compute~$\downarrow$} & \multicolumn{3}{>{\hspace{3.0pt}}c}{Latency (ms)~$\downarrow$}\\
\cmidrule(l{3.00pt}r{3.00pt}){2-3}\cmidrule(l{6.00pt}r{3.00pt}){4-6}
 & \colhead{Patches} & \colhead{GFLOPs} & \colhead{Vision} & \colhead{Selector} & \colhead{Answer}\\
\midrule
\textcolor{black!50}{Dense Uniform} & \textcolor{black!50}{256} & \dnone{\textcolor{black!50}{226.7}} & \dnone{\textcolor{black!50}{16.4}} & \textcolor{black!50}{--} & \textcolor{black!50}{355}\\
Average Pooling & 256 & \rpos{226.7}{4.09} & \rneg{16.4}{0.92} & 0.5 & 141\\
Medoid Selection & 256 & \rpos{226.7}{4.09} & \rneg{16.3}{0.91} & 0.7 & 141\\
Random Drop & 256 & \rpos{226.7}{4.09} & \rneg{16.3}{0.92} & 0.4 & 140\\
EVS~\cite{bagrov2025evs} & 256 & \rpos{226.7}{4.09} & \rneg{16.4}{0.92} & -- & 150\\
DivPrune~\cite{alvar2025divprune} & 256 & \rpos{226.7}{4.09} & \rneg{16.3}{0.91} & 1.6 & 141\\
V-CAST~\cite{lin2026vcast} & 256 & \rpos{226.7}{4.09} & \rneg{16.2}{0.90} & -- & 168\\
\arrayrulecolor{black!30}\midrule\arrayrulecolor{black}
Uniform & \phantom{0}64 & \rzero{\phantom{0}55.3}{1.00} & \rneg{13.7}{0.77} & -- & 142\\
\arrayrulecolor{black!30}\midrule\arrayrulecolor{black}
\rowcolor{gazerow}
\method{} (Ours) & \phantom{0}64 & \dnone{\phantom{0}55.5} & \dnone{17.9} & 0.9 & 141\\
\bottomrule
\end{tabular}
\endgroup
\end{table}

\begin{figure}[!t]
\centering
\includegraphics[width=\linewidth]{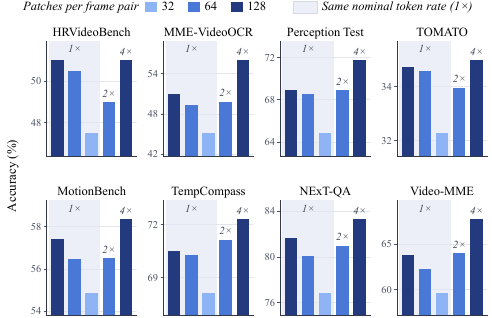}
\caption{\textbf{Visual budget ablation.} The three bars in the shaded region share the same nominal LLM visual token rate, with pair intervals of 1.2, 0.6, and 0.3\,s from left to right. The last three bars all use a 0.3\,s pair interval.}
\label{fig:exp_frontier}
\end{figure}

\begin{figure}[!t]
\centering
\includegraphics[width=\linewidth]{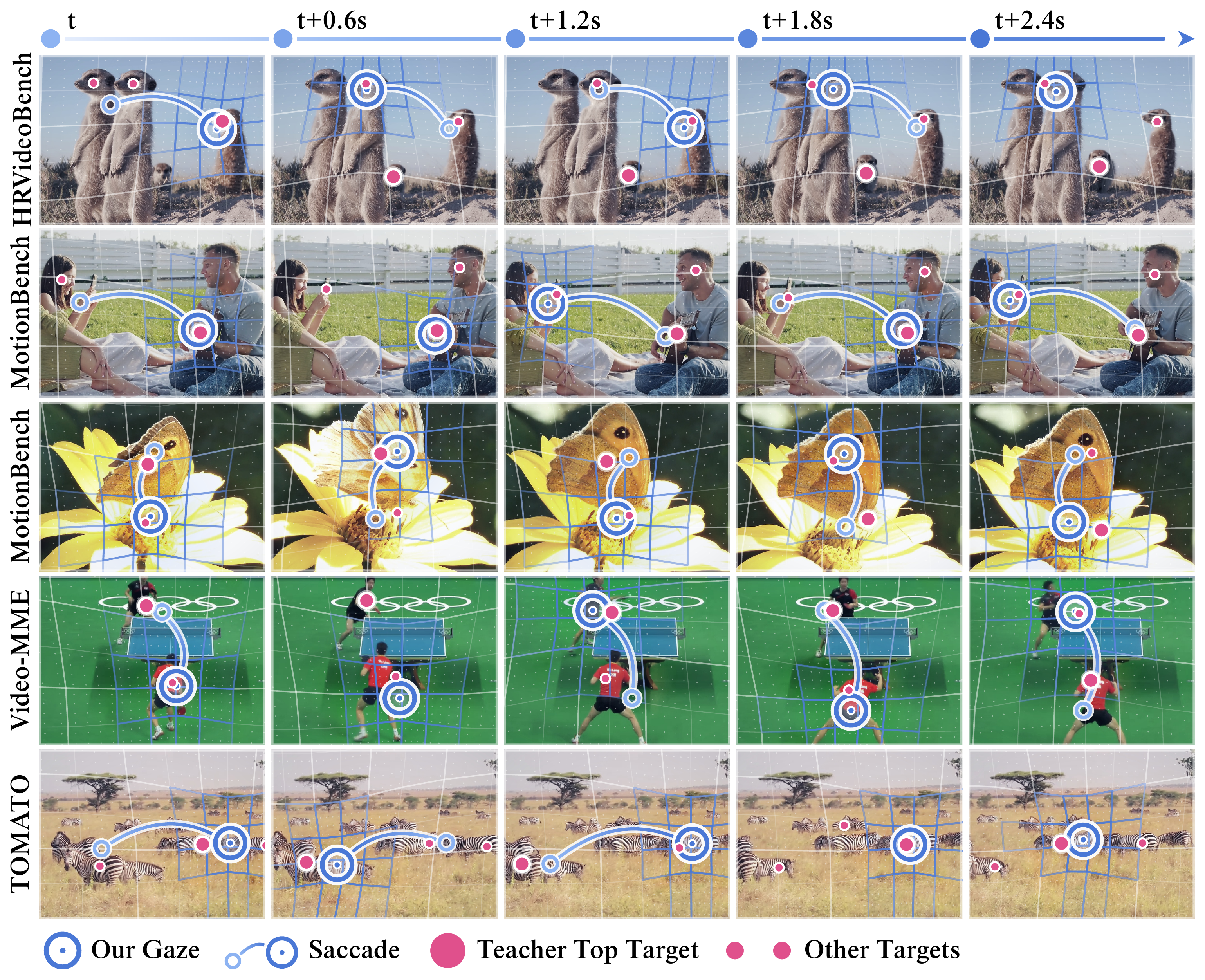}
\caption{\textbf{Autonomous gaze trajectories.} Columns show successive pairs' first frames. Curves visualize gaze shifts with camera-motion compensation where applicable; grids show source-space sampling layouts. Teacher targets are added after inference.}
\label{fig:exp_gaze}
\end{figure}

\begin{figure*}[!t]
\centering
\includegraphics[width=\textwidth]{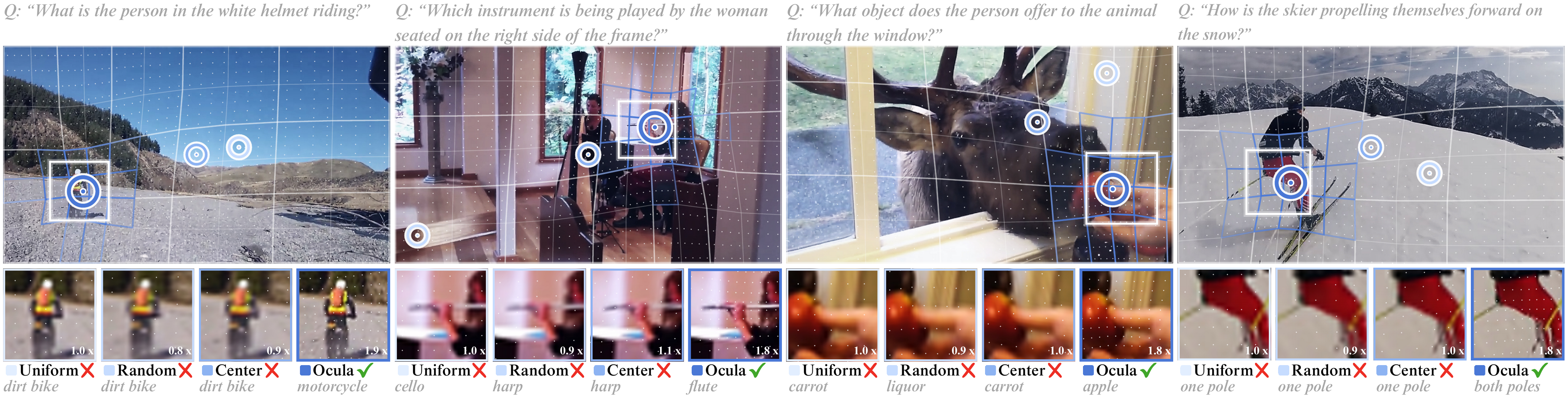}
\caption{\textbf{Gaze placement and answer recovery.} Selected examples where \method{} answers correctly and Uniform, Center, and Random do not. All methods, including Uniform, use \method{}'s adapted visual encoder and the same sparse budget. Insets compare the same source region within each example; multipliers give local linear sampling density relative to Uniform.}
\label{fig:exp_estimate}
\end{figure*}

\runinheading{Computation and latency.}
\method{} uses 75.5\% fewer visual FLOPs per frame pair than the token pruning baselines in \cref{tab:exp_efficiency}, measured as detailed in \cref{sec:app_compute}. By allocating the patch budget before encoding, it processes 64 patches instead of 256 and predicts the next gaze point from features of the same sparse encoder pass. Compared with Uniform at the same patch budget, \method{} achieves higher accuracy on six of eight benchmarks in \cref{tab:exp_placement} with 5.1\,ms of additional acquisition time per frame pair. Reusing the acquired representation shares the acquisition cost across a clip's questions. LLM prefill and option scoring are performed for each question, with comparable answer latency at the same LLM visual-token budget.

\runinheading{Allocating the visual budget.}
The visual encoder and gaze predictor are trained at the default nominal setting of 64 patches per frame pair and a 0.6\,s pair interval. We vary both quantities without retraining and predict gaze online, so these changes affect both the evidence retained for answering and the inputs guiding later gaze points. At the same nominal LLM visual-token rate, allocating more patches to fewer frame pairs improves accuracy on all eight benchmarks in \cref{fig:exp_frontier}. Even on the motion and temporal reasoning benchmarks, more frequent sampling does not fully compensate for coarser views in these settings.

At a 0.3\,s pair interval, increasing the patch budget also improves all eight benchmarks. With 128 patches per pair, shortening the interval from 1.2\,s to 0.3\,s improves seven benchmarks and matches the remaining one. Together, these comparisons favor preserving detail under a constrained nominal token rate and combining it with more frequent observations when the rate is increased. Full results and controlled placement comparisons are provided in \cref{sec:app_budget}.

\subsection{Understanding learned gaze}
\label{sec:exp_analysis}

\runinheading{Learned saccades and revisits.}
\Cref{fig:exp_gaze} shows the learned predictor combining longer saccades, local adjustments, and revisits as it chooses gaze points from its own acquired views, as detailed in \cref{sec:app_trajectories}. In table tennis, gaze moves from the near player to the far player and back, bringing each player into fine view at different moments. In the butterfly sequence, shorter shifts keep fine sampling around the wing and flower. Revisiting a region brings its current state back into fine view. One gaze point per frame pair can thus distribute detailed observations across scene elements over time while retaining coarse full-frame coverage at a fixed patch budget. All visual outputs remain in the video representation, supporting questions about different locations and times.

\runinheading{Gaze placement and answer recovery.}
We next test whether the spatial allocation of detail affects downstream understanding. We select 2,000 ST-Evidence-Instruct questions~\cite{wang2026evidence} on ViCaS videos~\cite{athar2025vicas} outside the visual encoder's QA training set. Each is answered correctly with dense uniform sampling but incorrectly with sparse uniform sampling, both using \method{}'s adapted visual encoder. This focuses the diagnostic on whether spatial reallocation can recover these answers at the sparse budget. With the encoder, frame schedule, warp, and sparse budget fixed, placing gaze near versus away from evidence during dataset-provided, model-generated intervals improves answer recovery by 10.95 percentage points. Both conditions retain full-frame coverage, so this difference reflects the allocation of sampling resolution within the same observed frames.

Without using questions or evidence annotations to select gaze, \method{} improves answer recovery by 4.50 percentage points over \textit{Random}. In the flute example in \cref{fig:exp_estimate}, denser sampling makes the instrument's fine structure more discernible, illustrating how spatial allocation can preserve answer-relevant detail. Full protocols and quantitative comparisons are provided in \cref{sec:app_rplus}.

\section{Conclusion and Discussion}
\label{sec:conclusion}

We explored active sparse perception through \method{}, whose own sparse observations guide where it acquires detail next. Each encoder pass contributes to both gaze prediction and a representation reused across questions. Our experiments collectively show that learned spatial allocation helps retain useful evidence under a fixed budget, supporting active sparse perception as a route to better visual encoders.

\runinheading{Limitations and outlook.}
Our prototype acquires evidence independently of downstream questions. Task-conditioned acquisition could combine task goals with acquired evidence to guide subsequent sampling. New observations could inform reasoning or action, whose evolving needs would redirect acquisition. A central question is whether existing evidence suffices for a decision and which further observations justify their cost. This judgment relies on evidence shaped by earlier sampling choices. Future policies should seek observations that test and, when needed, revise their current interpretation. They would also need to balance task-specific detail with evidence useful as goals change. In a changing scene, missed detail may no longer be available to revisit. Exploring these questions could advance active sparse perception toward sustained understanding of a changing world under limited resources.

{
    \small
    \bibliographystyle{ieeenat_fullname}
    \bibliography{references/references}
}

\clearpage
\twocolumn[
  \centering
  \Large
  \textbf{Appendix}\par
  \vspace{1.0em}
]
\pdfbookmark[0]{Appendix}{appendix}
\appendix
\newcommand{\supptablestyle}{%
  \footnotesize
  \setlength{\tabcolsep}{3pt}%
  \renewcommand{\arraystretch}{1.15}}
\newcommand{\suppcolhead}[1]{\mbox{\fontsize{6.5}{8.0}\selectfont#1}}
\newcolumntype{Y}{>{\centering\arraybackslash}X}
\newcommand{\suppgroupsep}{%
  \arrayrulecolor{black!30}\midrule\arrayrulecolor{black}}
\newcommand{\suppbenchmarkhead}[1][Method]{%
  #1 & \multicolumn{3}{c}{Visual perception~$\uparrow$}
  & \multicolumn{3}{c}{Motion \& temporal reasoning~$\uparrow$}
  & \multicolumn{2}{c}{General video QA~$\uparrow$}\\
  \cmidrule(l{1.45pt}r{1.45pt}){2-4}%
  \cmidrule(l{1.45pt}r{1.45pt}){5-7}%
  \cmidrule(l{1.45pt}r{1.45pt}){8-9}
  & \suppcolhead{HRVideoBench} & \suppcolhead{MME-VideoOCR}
  & \suppcolhead{Perception Test} & \suppcolhead{TOMATO}
  & \suppcolhead{MotionBench} & \suppcolhead{TempCompass}
  & \suppcolhead{NExT-QA} & \suppcolhead{Video-MME}\\}
\newcommand{\suppquestionhead}{%
  Question type & Questions & \multicolumn{4}{c}{Accuracy (\%)~$\uparrow$}\\
  \cmidrule(lr){3-6}
  & & Uniform & Center & Random & \method{}\\}

\setcounter{dbltopnumber}{3}
\numberwithin{table}{section}
\numberwithin{figure}{section}
\numberwithin{equation}{section}

\noindent \Cref{sec:app_method} details the sampling warp, gaze predictor, and two-stage training procedure. \Cref{sec:app_eval} describes how we sample each clip, score its questions, and measure computational cost. \Cref{sec:app_results} examines learned gaze across question types, visual budgets, model sizes, and observation formats. \Cref{sec:app_gaze_analysis} shows how gaze redistributes detail over time and tests whether directing it toward evidence can recover missed answers.

\section{Method Details}
\label{sec:app_method}

\subsection{Gaze-guided spatial resampling}
\label{sec:app_sampling}

In the default setting, the two frames of each pair share a gaze point and a sampling layout. The visual encoder receives a regular grid whose patches cover smaller source regions near gaze and larger regions in the periphery. We construct this grid from a density defined over the full source image. \Cref{sec:app_frame_protocol} specifies how we form frame pairs.

\runinheading{Sampling density.}
For a gaze point at source pixel $p_g$ in an $H\times W$ frame, we use the Cauchy profile $k_g(p)=(1+\lVert p-p_g\rVert^2/\lambda^2)^{-1}$ with scale $\lambda=2r(HW/\pi)^{1/2}$ and radius parameter $r=0.10$. A disk of radius $\lambda$ has the same area as a box extending $rW$ and $rH$ to either side of the gaze point. Let $m_g$ denote the frame average of $k_g$, and $m_c$ the corresponding average for a centered gaze. The sampling density is
\begin{equation}
 \rho_g(p)=1+\frac{\alpha(1-m_c)}{m_c(1-m_g)}\bigl(k_g(p)-m_g\bigr).
 \label{eq:app_density}
\end{equation}
The factor $(1-m_c)/(1-m_g)$ compensates for truncation of the profile at the image boundary. It preserves a unit mean and a peak of $1+\alpha(1-m_c)/m_c$ as gaze moves across the frame. For a centered gaze, \cref{eq:app_density} reduces to $\rho_c=(1-\alpha)+\alpha k_c/m_c$, so $\alpha$ is the fraction of sampling mass assigned to the Cauchy profile. We evaluate both averages at the cell centers of the flow solver's grid.

\runinheading{Warp construction.}
The warp $\mathcal W$ samples each frame at $X(u)$, where $u\in[0,W]\times[0,H]$ parameterizes the regular output grid in source-pixel coordinates and the map $X$ satisfies $\rho_g(X(u))\det\nabla X(u)=1$. We construct $X$ using a density flow following Dacorogna and Moser~\cite{dacorogna1990partial}. In our implementation, we solve $\Delta\psi=1-\rho_g$ with zero normal flux using a discrete cosine transform on a grid with 192 cells along the longer side, and integrate
\begin{equation}
 \frac{\mathrm{d}X_\tau}{\mathrm{d}\tau}=\frac{\nabla\psi(X_\tau)}{1+\tau\bigl(\rho_g(X_\tau)-1\bigr)},\qquad X_0(u)=u,
 \label{eq:app_flow}
\end{equation}
from $\tau=0$ to $1$ with 32 fourth-order Runge--Kutta steps, giving $X=X_1$. The zero-flux boundary condition keeps the frame boundary fixed as a set. For an output patch occupying $U_j$ in the regular grid, the continuous map gives
\begin{equation}
 \int_{X(U_j)}\rho_g(p)\,\mathrm{d}p
 =\int_{U_j}\mathrm{d}u=\frac{HW}{N},
 \label{eq:app_equal_mass}
\end{equation}
where $N$ is the number of output patches. Equal output areas therefore correspond to equal sampling mass, with smaller source footprints near the gaze point.

We solve the discrete Neumann problem with an orthonormal DCT-II, setting the zero-frequency coefficient to zero. We integrate the flow at patch corners and bilinearly interpolate their mapped coordinates within each patch to obtain the source positions of output pixels. This gives a full-frame sampling layout at the chosen patch budget. We check the sampled Jacobian determinant to exclude folded layouts.

\runinheading{Antialiased sampling.}
We estimate each output pixel's source footprint from the local Jacobian, using finite differences within its patch. Let $s_{\max}$ and $s_{\min}$ be its major and minor axis scales, each clamped to at least one source pixel. We use pyramid level $\max(\log_2 s_{\min}-0.5,0)$, interpolating linearly between adjacent levels. Eight taps are placed along the major axis at offsets
\begin{equation}
 \begin{aligned}
 d_k&=0.75\sqrt{s_{\max}^2-s_{\min}^2}\,q_k,\\
 q_k&=-1+\frac{2k}{7},\qquad k=0,\ldots,7,
 \end{aligned}
\end{equation}
with normalized weights proportional to $\exp(-2q_k^2)$. The pyramid uses antialiased bicubic downsampling. Within each level we use bilinear interpolation with border padding. Uniform sampling uses an antialiased bicubic resize.

\runinheading{Patch budget.}
A nominal budget of $N_0$ patches sets a target area of $256N_0$ pixels per output frame. We scale both source dimensions by the same factor to reach this area, then round each dimension to the nearest multiple of 32 pixels, with a minimum of 32. At the resulting size $H_o\times W_o$, the temporal patch embedding processes both frames jointly to produce $N=H_oW_o/16^2$ patches per pair. The $2\times2$ spatial merger produces $N/4$ LLM visual tokens. For example, a nominal 64-patch budget maps each $1280\times720$ frame to $160\times96$ pixels, giving 60 patches and 15 LLM visual tokens per pair.

\runinheading{Visual outputs and language-model interface.}
Each visual output $Z_t$ retains the merged main stream after block 26 and the three DeepStack streams from blocks 8, 16, and 24. The gaze predictor uses a separate set of intermediate features. All block indices are zero-based. The visual encoder keeps its original positional encoding on the regular output grid. Following Qwen3-VL~\cite{bai2025qwen3}, we precede each span of visual tokens with a textual timestamp. For each frame pair we use the timestamp of its second frame. On a grid of $R\times C$ tokens, a token whose four patches have mean source position $(x,y)\in[0,1]^2$ receives height and width indices $Ry-\tfrac12$ and $Cx-\tfrac12$, offset by the start index of its span. For warped views these indices can be fractional. For uniform views they reduce to the native integer indices.

At each episode boundary we reset the predictor state and retain the visual outputs of every preceding episode. Each question about the clip uses the same sequence of outputs $Z_t$, source positions, and timestamps. The language model performs prefill and option scoring separately for each question.

\subsection{Gaze predictor}
\label{sec:app_predictor}

\runinheading{Architecture.}
The gaze predictor for Qwen3-VL-8B has 2.72M parameters. It concatenates features from visual-encoder blocks 14 and 8 into 2,304 channels per patch and projects them to a width of 256. The memory contains four slots. The memory update and gaze readout each use one pre-norm attention block with eight heads and a feed-forward network of width 512, with GELU activations and no dropout. We encode source positions and gaze-relative displacements with Fourier features at eight octave frequencies and embed source extents in log space. An $8\times8$ gaze-history map records executed gaze points in source-image coordinates and decays with a half-life of 4\,s.

\runinheading{Evidence sequence.}
For each patch, we take the axis-aligned bounding box of its sampled source positions, pad it by half the mean spacing between adjacent samples along each grid axis, and clip it to the image. For the memory branch, we average patch features within each $2\times2$ group to obtain $\bar F_t$. We normalize and project these features, then add embeddings of source position, log-extent, and gaze-relative displacement. The group position is the mean of its sampled source locations. Its extent is the width and height of the box enclosing its four patch boxes. We normalize horizontal and vertical coordinates by the source width and height, respectively.

The context token $c_t$ encodes the interval since the previous observation, the expected interval to the next one, and the time since the episode reset. It also encodes the action used to acquire the current view through the gaze point, warp indicator, and saccade length. At the first observation of an episode we use the nominal pair interval as the expected interval. At subsequent observations we use the preceding interval. The embedded visual features, $c_t$, and a token $h_t$ for the decaying gaze-history map form the evidence sequence $E_t$.

\runinheading{Recurrent memory.}
Let $U$ denote the memory block, comprising self-attention over the slots, cross-attention from the slots to $E_t$, and an FFN. Each slot is addressed by a learned embedding plus an embedding of the current gaze point $g_t$. With a time-conditioned gate $\gamma_t$, the update is
\begin{equation}
\begin{aligned}
 \widehat M_t&=U(M_{t-1},E_t;g_t),\\
 M_t&=\operatorname{LayerNorm}\!\left(
 M_{t-1}+\gamma_t\odot(\widehat M_t-M_{t-1})
 \right).
\end{aligned}
\label{eq:app_memory_update}
\end{equation}
The gate applies a sigmoid to a linear projection of the three times in $c_t$, transformed with $\log(1+t)$, plus a learned bias per slot. It has one value per slot, shared across feature channels. The predictor state $s_t$ comprises $M_t$, the gaze-history map, and the latest action.

At an episode boundary, memory returns to its learned initial state. The gaze-history map is initialized with the centered first observation, and the previous action records a centered warped view with zero saccade length. Subsequent updates use the gaze points that were actually executed.

\runinheading{Gaze readout head.}
Each unmerged patch initializes a query from its visual embedding, source-box position and extent, gaze-relative displacement, and the gaze-history value sampled bilinearly at its box center. Queries attend to $E_t$, $M_t$, and all embedded unmerged patch features, without self-attention among the queries. For both the pooled visual keys in $E_t$ and the unmerged visual keys, the Gaussian bias of the window cross-attention is proportional to the negative squared distance from the query's source-box center, normalized per coordinate by that box's side lengths and by a learned window scale per attention head. Memory slots and the context tokens $c_t$ and $h_t$ receive no bias.

\runinheading{Gaze decoding.}
A shared linear layer produces the routing logit $a_{t,j}$ and offset $\delta_{t,j}$ from each readout vector. A separate layer predicts the two standard deviations of a diagonal Gaussian in logit space. We bound them to $[0.02,4]$ with a sigmoid in log-standard-deviation space and initialize them to one. To form the anchor $b_{t,j}$, we project the current gaze point onto the box, express it relative to the box's top-left corner, and divide by its side lengths. We then clip each coordinate to stay at least one source pixel inside the corresponding box edge and apply the logit. The Gaussian mean is $b_{t,j}+\delta_{t,j}$. At inference, we select the box with the highest routing logit, apply the sigmoid to its mean, and map the result back to source coordinates. This gives the coordinate-wise median within the selected box.

\subsection{Teacher annotations and ranked supervision}
\label{sec:app_supervision}

\runinheading{Teacher annotations.}
We use GPT-6.1-Sol as the offline teacher. For each next-gaze decision, it receives up to three reference frames in chronological order: the second frame of the previous pair and both frames of the current pair. The long side of each reference is at most 768 pixels. A uniformly downsampled view of the latest frame, capped at 16,384 pixels, lets the teacher assess which details a sparse view may lose. The timestamps of the next observation specify the prediction horizon. The teacher sees no future pixels, downstream questions, or views acquired by the predictor, and has no access to its memory or gaze history.

The teacher proposes up to three locations where finer sampling could reveal useful detail at the next observation. It gives higher priority to regions that are likely to remain locatable over the prediction horizon. Priorities range from 1 to 3, with 3 the highest, and may be tied.

\runinheading{Annotation format.}
The teacher expresses locations in normalized source coordinates measured from the top-left corner of the first frame of the next observation. It assigns single-frame priorities to this candidate pool. When two frames are scheduled, it also identifies by index the candidates suitable for a gaze point held across both frames and assigns each a pair-specific priority. When only one frame remains, it returns only single-frame priorities. The main model uses pair-specific targets. The repeated-frame model in \cref{sec:app_observation} uses the single-frame priorities from the same responses. Only the target coordinates and their ordinal priorities enter the gaze loss.

\runinheading{Ranked supervision.}
Targets use normalized source-image coordinates. We merge identical coordinates, retain their highest importance level, and order the distinct targets by importance. A tie group occupying ranks $n,\ldots,n+m-1$ receives the average of $1/n,\ldots,1/(n+m-1)$ per target; we then normalize the weights to sum to one. Thus three strictly ranked targets receive weights $6/11$, $3/11$, and $2/11$. If the first two are tied, they instead receive $9/22$ each and the third receives $2/11$. The weights depend only on the relative order and ties.

Each target is assigned to the first source box in patch order that contains it in the current sampling layout. If no box contains it, we select the box with the smallest point-to-box distance in normalized source coordinates. We express the target in box-relative coordinates and clip each coordinate to $[10^{-6},1-10^{-6}]$ before applying the logit.

The routing term is cross-entropy against the total target weight assigned to each box. For an occupied box, the coordinate term takes the negative log of the weighted average Gaussian density at its target logits, weighted by that box's total target weight. This retains alternative target locations in the loss instead of first averaging their coordinates. Both terms have unit coefficients. Densities are evaluated in logit coordinates, without the Jacobian of the mapping to source coordinates. We average the loss over labeled decisions within each episode and then over episodes in the batch. Unlabeled decisions use greedy decoding and contribute no loss.

\subsection{Two-stage training}
\label{sec:app_training}

We first adapt the visual encoder for sparse, warped inputs and then train the gaze predictor on the frozen adapted encoder. The language model remains frozen throughout. Both stages use AdamW with $\beta_1=0.9$, $\beta_2=0.999$, and $\epsilon=10^{-8}$. The Qwen backbone runs in bfloat16; LoRA parameters and gaze-predictor computations use float32. Features supplied to the predictor are converted to float32. Both stages of the 8B model use four NVIDIA L20X GPUs.

\runinheading{Training data.}
\Cref{tab:app_training_data} lists source videos and supervised examples for both stages. For visual-encoder training, we use multiple-choice questions from the 0--30\,s and 30--60\,s YouTube subsets of the LLaVA-Video training collection~\cite{zhang2024llavavideo}, the training splits of NExT-QA~\cite{xiao2021nextqa} and Perception Test~\cite{patraucean2023perception}, and ST-Evidence-Instruct~\cite{wang2026evidence} questions about ViCaS training videos~\cite{athar2025vicas}. We remove 253 questions that duplicate another question of the same video or list their correct option twice. The gaze predictor uses teacher-labeled decisions from LLaVA-Video, NExT-QA, and Perception Test videos, together with videos from the MotionBench caption training set~\cite{hong2025motionbench}, without their captions or questions. The two stages share 5,533 source videos. Labeled decisions have one, two, or three ranked targets in 10\%, 57\%, and 33\% of cases, respectively.

For each stage, 64 further videos, 16 per dataset, are held out for development: 576 questions for the visual encoder and 2,927 labeled decisions for the gaze predictor. Both stages use their final checkpoints, without selection on the development splits. We matched source-video identifiers across the training manifests and the evaluation splits in \cref{tab:exp_datasets} using each dataset's naming convention. The two sets of identifiers are disjoint, including those for the MotionBench caption and evaluation videos.

\begin{table}[t]
\caption{\textbf{Training data.} Video counts are unique within each dataset and training stage. The visual encoder is trained on questions and the gaze predictor on teacher-labeled decisions.}
\label{tab:app_training_data}
\centering
\begingroup
\supptablestyle
\begin{tabular*}{\columnwidth}{@{\extracolsep{\fill}}lrrrr@{}}
\toprule
Dataset & \multicolumn{2}{c}{Visual encoder} & \multicolumn{2}{c}{Gaze predictor} \\
\cmidrule(lr){2-3}\cmidrule(l){4-5}
 & Videos & Questions & Videos & Decisions \\
\midrule
LLaVA-Video & 5,023 & 84,596 & 3,583 & 187,664 \\
ViCaS & 4,744 & 32,460 & -- & -- \\
NExT-QA & 2,634 & 22,746 & 1,783 & 129,994 \\
Perception Test & 690 & 2,306 & 704 & 25,868 \\
MotionBench captions & -- & -- & 2,864 & 41,720 \\
\suppgroupsep
\textbf{Total} & \textbf{13,091} & \textbf{142,108} & \textbf{8,934} & \textbf{385,246} \\
\bottomrule
\end{tabular*}
\endgroup
\end{table}

\runinheading{Visual encoder training.}
We apply LoRA~\cite{hu2022lora} with rank 32, scaling parameter 64, and no dropout to all 116 linear layers of the Qwen3-VL-8B-Instruct~\cite{bai2025qwen3} visual encoder. These comprise the attention and feed-forward projections in its 27 blocks and the linear layers of the main and three DeepStack mergers, giving 17.7M trainable parameters. The pretrained weights, patch embedding, positional encoding, and language model remain frozen. We minimize cross-entropy over the option-letter logits used in evaluation, with questions weighted so that each dataset contributes in proportion to its number of videos. Each update uses 16 question groups; a group contains up to four questions about one video, sharing one visual-encoder pass. The peak learning rate is $5\times10^{-5}$, with 200 warm-up updates followed by cosine decay to one tenth of the peak. Weight decay is 0.01 and gradient-norm clipping is 1.0.

During visual-encoder training, we make two passes over the question groups, presenting each group once at $\alpha=0.43$ and once at $\alpha=0.60$, with the default frame schedule and patch budget. Each episode contains up to 16 frame pairs. Its first gaze point is at the image center. On each visit to a video, we choose stored-trajectory replay with probability 0.8 and uniformly random gaze points with probability 0.2. The trajectory-generating predictor is trained on the pretrained visual encoder at $\alpha=0.26$, using features from blocks 24 and 18, episodes starting from a uniform view, and a constant teacher-forcing probability of 0.5. It is supervised by the teacher's top target, with routing weights spread over source boxes by a Gaussian around that target. Its online gaze points are stored and replayed during visual-encoder training.

\runinheading{Gaze predictor training.}
We initialize the gaze predictor randomly and train it for 10,000 updates on the frozen adapted encoder at $\alpha=0.43$. The learning rate is constant at $10^{-4}$, with weight decay 0.01. Gradient norms are clipped at 1.0 separately for the readout and decoding parameters and for the evidence and memory parameters. Each update uses 16 episodes, four from each of the four gaze-supervision datasets, with horizontal flips at probability 0.5. An episode contains at most 16 consecutive frame pairs and starts with centered gaze and a reset predictor state.

Within each dataset, we shuffle source videos and rotate among clips from the same source on successive visits. For each clip, we shuffle the eligible episode starts and visit each once before repeating a window. Each eligible window contains at least one labeled decision. Gradients propagate through recurrent memory within the episode. We detach the executed gaze coordinates between acquisition steps.

At labeled decisions, the teacher-forcing probability decreases linearly from 0.5 to zero over the first half of predictor training. Teacher-forced gaze points are sampled from the ranked targets in proportion to their supervision weights; other decisions use greedy predictions. During the second half, we optimize the ranked loss on observations acquired entirely through the predictor's own decisions after each centered start.

\section{Evaluation Protocol}
\label{sec:app_eval}

\subsection{Benchmarks and answer scoring}
\label{sec:app_benchmarks}

\Cref{tab:exp_datasets} lists the eight video QA benchmarks. We report multiple-choice accuracy over questions within each benchmark. Where we report a benchmark mean, each benchmark receives equal weight. For Qwen3-VL-based methods, a single user turn contains the visual tokens, the question, and the lettered options on separate lines in their original order, followed by \emph{Answer with only the letter of the correct option.} We score each option by its letter's next-token logit and select the highest. We evaluate Video-MME without subtitles. For MotionBench, we use the development questions with public answers and exclude one single-option question. We count unanswered questions as incorrect. \method{} answers all 39,141 questions.

\begin{table}[t]
\caption{\textbf{Evaluation splits.} We count distinct source videos and evaluated clips separately within each benchmark. MCQ denotes the multiple-choice subset.}
\label{tab:exp_datasets}
\centering
\begingroup
\supptablestyle
\begin{tabular*}{\columnwidth}{@{\extracolsep{\fill}}llrrr@{}}
\toprule
Benchmark & Split & Sources & Clips & Questions \\
\midrule
HRVideoBench~\cite{ren2025vista} & Full & 200 & 200 & 200 \\
MME-VideoOCR~\cite{shi2025mmevideoocr} & MCQ & 1,121 & 1,121 & 1,456 \\
Perception Test~\cite{patraucean2023perception} & Val & 5,260 & 5,260 & 19,140 \\
TOMATO~\cite{shangguan2025tomato} & Full & 690 & 1,397 & 1,484 \\
MotionBench~\cite{hong2025motionbench} & Dev & 2,520 & 2,705 & 4,017 \\
TempCompass~\cite{liu2024tempcompass} & MCQ & 315 & 410 & 1,580 \\
NExT-QA~\cite{xiao2021nextqa} & Test & 1,000 & 1,000 & 8,564 \\
Video-MME~\cite{fu2025videomme} & Full & 900 & 900 & 2,700 \\
\suppgroupsep
\textbf{Total} & & \textbf{12,006} & \textbf{12,993} & \textbf{39,141} \\
\bottomrule
\end{tabular*}
\endgroup
\end{table}

\subsection{Frame schedule and placement controls}
\label{sec:app_frame_protocol}

\runinheading{Frame sampling.}
At each nominal sampling time, spaced 0.3\,s apart by default, we take the latest available source frame and discard duplicate frame indices. If the sequence exceeds the frame cap, we subsample uniformly across the full clip. The default cap of 256 frames applies to 930 of the 12,993 clips, including 774 of the 900 Video-MME clips. We group consecutive retained frames into nonoverlapping pairs and repeat the last frame if the count is odd. Both frames in a pair share one gaze point.

We divide each clip into episodes of at most 16 pairs, matching the training episode length. Each episode begins with a reset predictor state and a centered gaze point. These centered starts account for 7.5\% of observations at the default setting. The frame schedule is fixed before acquisition. Within an episode the predictor uses the observations acquired so far to choose the next gaze point.

\runinheading{Placement controls and pretrained references.}
\textit{Center}, \textit{Random}, and \method{} use the same LoRA-adapted visual encoder, warp, frame schedule, and centered episode starts. Center keeps the gaze point at the image center. Random draws each subsequent point uniformly over the frame. \method{} chooses it from the observations acquired so far. All three encode the same frames and produce the same number of LLM visual tokens for each clip.

\textit{Uniform} uses the original pretrained Qwen3-VL weights and resizes the same frames to the sparse output grid. Comparing \method{} with this reference measures the combined effect of encoder adaptation, the warp, and learned placement in both the 8B and 4B evaluations. \textit{Dense Uniform} uses the same pretrained weights at four times the nominal patch and LLM visual-token budgets.

\subsection{Token pruning baselines}
\label{sec:app_pruning}

\runinheading{Dense inputs and token budgets.}
All pruning baselines use pretrained weights and the same frame schedule as Uniform. We construct their dense input grid by doubling both spatial dimensions of the actual sparse grid. Each pair therefore has exactly four times as many patches and merged tokens, corresponding to nominal counts of 256 patches and 64 LLM visual tokens. Dense Uniform passes all these tokens to the language model. Pruning targets one quarter of the dense output, or nominally 16 tokens per pair, with the clip-level allocations described below. Actual grid sizes depend on aspect-ratio rounding. Token selections retain the corresponding source positions and entries in all DeepStack streams.

\runinheading{Spatial compression.}
Average Pooling averages spatial $2\times2$ groups after the merger, using float32 accumulation before conversion back to the feature dtype. It applies the same pooling to each DeepStack stream and assigns the group-center position. Medoid Selection keeps the token with the highest cosine similarity to its group mean, together with that token's source position. Random Drop samples 25\% of the encoded tokens uniformly at random within each frame pair.

For DivPrune~\cite{alvar2025divprune}, we adapt the greedy max--min cosine-diversity selector to the post-merger Qwen3 features, independently for each frame pair. It retains exactly one quarter of each pair's encoded tokens, using float32 scores and deterministic first-index tie breaking.

\runinheading{Temporal allocation.}
EVS~\cite{bagrov2025evs} measures change as one minus the cosine similarity between normalized post-merger features at the same grid location in consecutive pairs. It keeps the first pair in full and selects the remaining tokens by change score across the clip. On clips with fewer than four pairs, the first pair alone exceeds the clip's budget. This raises the mean token count per question by at most 1.21\% on these benchmarks.

For V-CAST~\cite{lin2026vcast}, we use the released Qwen3 selector over the complete clip, treating each frame pair as one temporal unit. It allocates one quarter of the clip's encoded tokens across pairs using feature-trajectory curvature with temperature 0.7, then ranks spatial tokens by feature distinctiveness and normalized feature norm.

\subsection{Released patch-selection systems}
\label{sec:app_external}
\begin{table*}[!t]
\caption{\textbf{OneVision acquisition configurations.} Video QA accuracy (\%) under the per-video LLM visual-token cap set by \method{}. The main comparison uses adaptive grouping. The fixed configuration changes both grouping and budget allocation. Bold marks the best accuracy on each benchmark.}
\label{tab:app_onevision}
\centering
\begingroup
\supptablestyle
\setlength{\tabcolsep}{1.45pt}
\begin{tabularx}{\textwidth}{p{92pt}*{8}{Y}}
\toprule
\suppbenchmarkhead
\midrule
OneVision, adaptive & 48.00 & 44.51 & 60.31 & 28.37 & 52.65 & 69.30 & 79.26 & 58.96\\
OneVision, fixed & \textbf{54.00} & 45.05 & 60.30 & 29.18 & 53.50 & \textbf{71.14} & 78.79 & 59.81\\
\suppgroupsep
\rowcolor{gazerow}
\method{} (Ours) & 50.50 & \textbf{49.31} & \textbf{68.53} & \textbf{34.57} & \textbf{56.46} & 70.25 & \textbf{80.09} & \textbf{62.30}\\
\bottomrule
\end{tabularx}
\endgroup
\end{table*}

\runinheading{Released models.}
We evaluate AutoGaze~\cite{shi2026autogaze} with NVILA-8B-HD-Video~\cite{liu2025nvila} and OneVision~\cite{tang2026onevision} with LLaVA-OneVision-2-8B-Instruct~\cite{an2026llavaonevision2}. We use the released visual encoders, projectors, language models, and patch-selection components. We adjust the acquisition settings through each system's native interface to meet the per-video LLM visual-token cap.

\runinheading{Shared visual-token cap.}
For each evaluation clip $v$, we set $B_v$ to the number of LLM visual tokens that \method{} actually produces at the default setting. Clips from the same source video each receive their own cap. Each external method $m$ must satisfy $T_m(v)\leq B_v$, where $T_m(v)$ is the number of visual embeddings entering its language model. For AutoGaze this count includes tokens from thumbnails, repeated-frame inputs, and projector padding. For OneVision it includes the merger outputs for all retained canvases. We exclude textual timestamps and chat-formatting tokens. Each language model receives the entire visual sequence produced by its native selector and projector.

We report budget utilization as $\sum_v q_vT_m(v)/\sum_v q_vB_v$, where $q_v$ is the number of evaluated questions about clip $v$. On this question-weighted measure, AutoGaze and OneVision use 99.9\% and 92.6\% of the available tokens, respectively. \Cref{tab:exp_main} reports their nominal patch counts per 16 LLM visual tokens using patch-to-token ratios of 9:1 and 4:1, respectively. We use the actual token counts, including padding, to enforce the cap.

\runinheading{Configuration selection.}
For the main comparison we evaluate three AutoGaze allocations and three OneVision allocations with adaptive grouping on the held-out development data in \cref{sec:app_training}. The split contains 576 questions on 64 videos, with 16 videos each from LLaVA-Video, NExT-QA, Perception Test, and ViCaS. For each system we choose the allocation with the highest mean accuracy across the four datasets and use it on all eight benchmarks. Within that allocation, geometry depends on clip dimensions, length, and the token cap. Acquisition uses no question text or answer options.

\runinheading{AutoGaze acquisition.}
We use the released selector's fixed-ratio interface to set patch quotas with task-loss-based early stopping disabled. The three allocations cap candidate frames and spatial tiles at $(128,4)$, $(64,16)$, and $(16,48)$, respectively. Their development accuracies are 70.78\%, 72.83\%, and 75.62\%. We use the 16-frame allocation with four thumbnails. Candidate frames are sampled uniformly across the full clip. Sources shorter than 16 frames repeat frames to complete the native input chunk. The processor selects a feasible tile grid for each clip according to its aspect ratio and token cap.

Our budget allocator converts $B_v$ into tile and thumbnail selection quotas, accounting for the projector's integer rounding. It targets one quarter of the budget for thumbnails and gives the first frame of each chunk a relative allocation weight of $10/3$, compared with one for each remaining frame. The quotas are supplied through the native gazing-ratio parameters, while both task-loss requirements are set to \texttt{None}. The released selector chooses the patch locations under these quotas. We verify that the final visual-token count agrees with the allocation and satisfies the cap.

\runinheading{OneVision acquisition.}
We retain the released codec evaluation's readiness-based grouping with automatic thresholds, a reference group size of 32 frames, four output canvases per group, and group-size bounds of 8 and 128 frames. The processor preserves full anchor frames and selects $2\times2$ patch blocks using codec bit costs, retaining their source positions. Within this adaptive grouping setup, allocations targeting 4, 8, and 16 canvases achieve development accuracies of 72.62\%, 72.76\%, and 69.20\%, respectively, averaged equally across the four sources. We therefore use the 8-canvas allocation, which uses up to 64 uniformly sampled candidate frames over the full clip. Adaptive grouping determines the actual canvas count.

To satisfy $B_v$, we search the native canvas-resolution parameter with at most seven attempts per search and retain the feasible candidate using the most tokens among the evaluated resolutions. We count actual merger outputs after removing fully padded canvases with the released helper. If the primary geometry cannot fit, a predefined fallback uses eight candidate frames and a reference group size of eight while retaining readiness-based grouping. The 100 videos with fewer than eight source frames use the released model's frame-input path. Where codec compatibility requires transcoding, we preserve the mapping to the decoded-frame timeline and validate frame counts.

\runinheading{Fixed grouping in OneVision.}
The main comparison uses the adaptive allocation selected on the development set. To examine sensitivity to the acquisition configuration, we also evaluate OneVision's released fixed-grouping option under the same per-video cap. For a clip with $F\geq4$ source frames, the number of groups is
\begin{equation*}
 G=\min\!\left\{
 \max\!\left(1,\left\lfloor\frac{B_v}{1024}+0.5\right\rfloor\right),
 \left\lfloor\frac{F}{4}\right\rfloor
 \right\}.
\end{equation*}
Each group contains $\min(32,\lfloor F/G\rfloor)$ candidate frames and produces four canvases. We sample candidate frames uniformly across the clip. A binary search over the released resize routine selects the largest feasible canvas geometry, in multiples of 28 pixels, under $B_v$. This configuration uses 94.1\% of the available budget and scores higher than adaptive grouping on six benchmarks in \cref{tab:app_onevision}. It also exceeds \method{} on HRVideoBench and TempCompass. \method{} scores higher on the other six benchmarks.

\runinheading{Answer scoring.}
Both systems retain their native chat formatting. We provide the same question text, original option order, and instruction to answer with the option letter as for \method{}. The prediction is the option letter with the highest next-token logit. Acquisition decisions and selected visual inputs are fixed per video and shared across its questions. Both evaluations cover all 39,141 questions on 12,993 clips without failed questions.

\subsection{Computation and latency}
\label{sec:app_compute}

\runinheading{Measurement setup.}
We measure computation and latency on one NVIDIA RTX 4090 with a bfloat16 backbone, PyTorch's scaled dot-product attention, and batch size one. We use one question per video and 12 videos per benchmark, for 96 questions in total. After two untimed warm-up questions, we make one untimed pass to count FLOPs and three timed passes for each evaluation question. We rotate the order of methods across questions and timed passes. Timing starts from decoded frames, with GPU synchronization at stage boundaries.

\runinheading{Stages and aggregation.}
The Vision stage includes input sampling and visual encoding. The Selector stage includes per-observation token selection or gaze prediction. We divide each stage's elapsed time by the number of frame pairs in the clip and report milliseconds per pair. The Answer stage includes clip-level selection where applicable, followed by language-model prefill and option scoring, and is measured in milliseconds per question. For each stage, we take the median of the three timed passes per question and then average over questions. For total acquisition latency, we sum Vision and Selector within each pass before taking the median.

We count tensor operations for visual encoding and per-observation selection or gaze prediction with \texttt{torch.utils.flop\_counter}. For GFLOPs per pair, we divide each question's count by its number of frame pairs and average across the 96 questions. Observations are processed sequentially at batch size one as they arrive. Compiled host code computes the sampling layout, and CUDA graphs replay the predictor's forward pass. At the default budget the predictor takes 0.9\,ms per pair. Within the Vision stage (17.9\,ms per pair for \method{} versus 13.7\,ms for Uniform), encoding the 64-patch grid with LoRA takes 13.9\,ms, while computing the warp layout and antialiased resampling accounts for the remaining 4.0\,ms. Because single-pair ViT execution does not saturate the RTX 4090, the $4.09\times$ reduction in visual FLOPs relative to dense encoding yields a modest wall-clock difference at batch size one.

\runinheading{V-CAST timing.}
V-CAST uses a separate evaluation implementation in the same job. For each latency stage, we measure the ratio of V-CAST to Uniform within that implementation and multiply it by the Uniform latency in the main implementation.

\runinheading{Timing repeatability.}
For methods measured with the shared profiler, acquisition-latency ratios to Uniform varied by at most 1.4\% across three RTX 4090 runs. On an NVIDIA L40S, these ratios differed from the main RTX 4090 run by at most 3.5\%.

\section{Additional Results}
\label{sec:app_results}

\subsection{Gaze placement and question types}
\label{sec:app_question_types}
\begin{table*}[!t]
\caption{\textbf{Video QA accuracy by question type (\%).} All methods use the nominal 1$\times$ LLM visual-token budget. Uniform uses the original pretrained weights. Center, Random, and \method{} share the adapted visual encoder and warp. Overall rows pool all questions within each benchmark. Bold marks the best accuracy in each row.}
\label{tab:app_benchmark_breakdown}
\centering
\begingroup
\supptablestyle
\setlength{\tabcolsep}{6pt}
\begin{tabular*}{\textwidth}{@{\extracolsep{\fill}}lrrrr>{\columncolor{gazerow}[\tabcolsep][0pt]}r@{}}
\toprule
\suppquestionhead
\midrule
\multicolumn{6}{@{}l}{\textbf{HRVideoBench}} \\
Object & 114 & \textbf{58.77} & 54.39 & 53.51 & 54.39 \\
Action & 86 & 40.70 & 41.86 & 40.70 & \textbf{45.35} \\
\cmidrule(lr){2-6}
\textbf{Overall} & \textbf{200} & \textbf{51.00} & 49.00 & 48.00 & 50.50 \\
\suppgroupsep
\multicolumn{6}{@{}l}{\textbf{MME-VideoOCR}} \\
Visual text QA & 200 & 42.50 & \textbf{43.00} & 41.00 & 42.50 \\
Attribute recognition & 149 & 46.31 & 48.99 & \textbf{55.03} & 54.36 \\
Text grounding & 200 & 55.00 & 54.50 & 59.00 & \textbf{64.00} \\
Text-based reasoning & 150 & 44.00 & 48.00 & 46.67 & \textbf{50.67} \\
Change detection and tracking & 200 & 44.50 & \textbf{48.50} & 47.00 & 45.50 \\
Robust video testing & 107 & 49.53 & 47.66 & 50.47 & \textbf{51.40} \\
Special text parsing & 200 & 42.50 & 43.00 & 48.00 & \textbf{48.50} \\
Cross-frame text understanding & 50 & 36.00 & 36.00 & \textbf{38.00} & 36.00 \\
Text-based video understanding & 200 & 43.50 & 41.50 & \textbf{44.00} & 43.50 \\
\cmidrule(lr){2-6}
\textbf{Overall} & \textbf{1,456} & 45.47 & 46.36 & 48.28 & \textbf{49.31} \\
\suppgroupsep
\multicolumn{6}{@{}l}{\textbf{Perception Test}} \\
Descriptive & 15,858 & 64.71 & 68.94 & 68.78 & \textbf{70.39} \\
Explanatory & 2,286 & 51.57 & 60.06 & 61.50 & \textbf{63.56} \\
Predictive & 639 & \textbf{44.60} & 43.66 & 42.88 & \textbf{44.60} \\
Counterfactual & 357 & 50.98 & 55.74 & 54.62 & \textbf{60.50} \\
\cmidrule(lr){2-6}
\textbf{Overall} & \textbf{19,140} & 62.22 & 66.79 & 66.78 & \textbf{68.53} \\
\suppgroupsep
\multicolumn{6}{@{}l}{\textbf{Video-MME}} \\
Counting Problem & 268 & \textbf{44.40} & 38.81 & 37.69 & 43.28 \\
Information Synopsis & 323 & \textbf{79.57} & 78.02 & 77.71 & 79.26 \\
Object Reasoning & 454 & 59.47 & 59.03 & \textbf{60.57} & 59.69 \\
Object Recognition & 354 & 63.84 & 63.56 & \textbf{66.10} & 65.54 \\
Action Recognition & 313 & 61.66 & 61.66 & \textbf{61.98} & 60.38 \\
Spatial Reasoning & 56 & \textbf{80.36} & 73.21 & \textbf{80.36} & \textbf{80.36} \\
Action Reasoning & 285 & \textbf{57.89} & 55.09 & 56.49 & 55.79 \\
OCR Problems & 139 & \textbf{58.99} & 56.12 & 56.12 & 56.12 \\
Attribute Perception & 222 & 76.13 & \textbf{78.83} & 75.68 & 73.87 \\
Temporal Perception & 55 & 69.09 & 65.45 & 72.73 & \textbf{76.36} \\
Spatial Perception & 54 & 57.41 & 66.67 & \textbf{70.37} & 68.52 \\
Temporal Reasoning & 177 & 51.41 & 51.98 & 49.72 & \textbf{52.54} \\
\cmidrule(lr){2-6}
\textbf{Overall} & \textbf{2,700} & \textbf{62.44} & 61.37 & 61.96 & 62.30 \\
\bottomrule
\end{tabular*}
\endgroup
\end{table*}

\begin{table*}[!t]
\caption{\textbf{Video QA accuracy by question type (\%), continued.} All methods use the nominal 1$\times$ LLM visual-token budget. Overall rows pool all questions within each benchmark. The before/after row on NExT-QA combines TN and TP questions. Bold marks the best accuracy in each row.}
\label{tab:app_benchmark_breakdown_temporal}
\centering
\begingroup
\supptablestyle
\setlength{\tabcolsep}{6pt}
\begin{tabular*}{\textwidth}{@{\extracolsep{\fill}}lrrrr>{\columncolor{gazerow}[\tabcolsep][0pt]}r@{}}
\toprule
\suppquestionhead
\midrule
\multicolumn{6}{@{}l}{\textbf{TOMATO}} \\
Count & 292 & 34.25 & \textbf{40.41} & 39.38 & 38.70 \\
Direction & 403 & 29.03 & 30.02 & 31.27 & \textbf{32.75} \\
Rotation & 286 & \textbf{27.97} & 25.17 & 21.33 & 25.17 \\
Velocity and frequency & 210 & 34.76 & 45.71 & \textbf{47.14} & 46.67 \\
Shape and trend & 223 & 28.25 & 33.63 & \textbf{35.87} & 34.53 \\
Visual cues & 70 & \textbf{30.00} & 28.57 & 27.14 & \textbf{30.00} \\
\cmidrule(lr){2-6}
\textbf{Overall} & \textbf{1,484} & 30.59 & 33.83 & 33.69 & \textbf{34.57} \\
\suppgroupsep
\multicolumn{6}{@{}l}{\textbf{MotionBench}} \\
Action Order & 518 & \textbf{45.95} & 43.44 & 42.66 & 45.56 \\
Motion Recognition & 1,478 & 55.48 & 61.43 & 61.91 & \textbf{62.45} \\
Location-related Motion & 546 & 56.41 & \textbf{58.61} & 58.06 & 58.06 \\
Repetition Count & 400 & 27.50 & \textbf{31.75} & 29.25 & 31.50 \\
Motion-related Objects & 690 & \textbf{65.51} & 63.62 & 64.35 & 64.20 \\
Camera Motion & 385 & 52.47 & 56.10 & \textbf{58.70} & 57.92 \\
\cmidrule(lr){2-6}
\textbf{Overall} & \textbf{4,017} & 53.02 & 55.64 & 55.76 & \textbf{56.46} \\
\suppgroupsep
\multicolumn{6}{@{}l}{\textbf{TempCompass}} \\
Action & 338 & 92.60 & 94.67 & 95.27 & \textbf{96.15} \\
Order & 302 & 71.19 & 74.83 & \textbf{75.17} & 74.83 \\
Speed & 317 & \textbf{56.47} & 51.74 & 52.68 & 53.94 \\
Direction & 335 & 50.75 & 48.66 & \textbf{52.84} & 48.96 \\
Attribute change & 288 & \textbf{78.12} & \textbf{78.12} & \textbf{78.12} & 77.78 \\
\cmidrule(lr){2-6}
\textbf{Overall} & \textbf{1,580} & 69.75 & 69.49 & \textbf{70.76} & 70.25 \\
\suppgroupsep
\multicolumn{6}{@{}l}{\textbf{NExT-QA}} \\
Why (CW) & 3,329 & 77.41 & 79.84 & 79.69 & \textbf{80.62} \\
How (CH) & 1,173 & 75.62 & 78.35 & 78.09 & \textbf{79.62} \\
Before/after (TN, TP) & 1,492 & 71.65 & 75.40 & 75.67 & \textbf{76.61} \\
When (TC) & 1,165 & 78.54 & 78.71 & \textbf{80.17} & 80.09 \\
Count (DC) & 322 & 63.66 & 63.98 & 61.18 & \textbf{64.91} \\
Location (DL) & 483 & 92.75 & 94.00 & \textbf{94.41} & 93.37 \\
Other (DO) & 600 & 81.17 & 83.33 & 82.83 & \textbf{84.17} \\
\cmidrule(lr){2-6}
\textbf{Overall} & \textbf{8,564} & 76.93 & 79.16 & 79.19 & \textbf{80.09} \\
\bottomrule
\end{tabular*}
\endgroup
\end{table*}

\runinheading{Gaze placement.}
At the default budget, \method{} scores higher than Center on all eight benchmarks and higher than Random on seven, with TempCompass the exception. Averaged over benchmarks, the gains are 1.30 percentage points over Center and 0.95 over Random. These improvements hold both on benchmarks with training splits in \cref{tab:app_training_data} and on unseen benchmarks such as MME-VideoOCR and TOMATO. Center keeps fine sampling at a fixed location. Random moves it independently of the acquired views. With the encoder, warp, and token budget fixed, the comparison tests whether the predictor can use previous observations to select a more informative location.

\runinheading{Accuracy by question type.}
\Cref{tab:app_benchmark_breakdown,tab:app_benchmark_breakdown_temporal} report accuracy by question type for all eight benchmarks. Each overall row pools the correct answers across all questions in that benchmark.

\runinheading{Visual detail and reasoning.}
On text grounding in MME-VideoOCR, \method{} improves over Center and Random by 9.50 and 5.00 percentage points, respectively. The same advantage does not extend to cross-frame text understanding. Of its 50 questions, Uniform, Center, and \method{} each answer 18 correctly. HRVideoBench likewise shows why a benchmark total can mask differences between tasks. Relative to Uniform, \method{} answers more action questions correctly and fewer object questions.

On Perception Test, \method{} improves both explanatory and counterfactual accuracy over the two placement controls. The gains on counterfactual questions are 4.76 points over Center and 5.88 over Random. On NExT-QA, the same pattern holds for why, how, and before/after questions. Each policy passes its acquired observations to the same frozen language model. These gains show how choosing where to sample can support reasoning about events.

\runinheading{Motion and temporal evidence.}
On TempCompass, \method{} answers 23 more action and order questions correctly than Uniform and 15 fewer across the other types. Speed questions illustrate how the choice of reference affects this comparison. \method{} scores 2.52 points below pretrained Uniform. With the adapted encoder and warp held fixed, learned placement improves speed accuracy by 2.21 points over Center and 1.26 over Random.

On TOMATO's velocity and frequency questions, \method{} gains 11.90 points over Uniform, and Random scores slightly higher still. On motion recognition in MotionBench, \method{} exceeds pretrained Uniform and both matched placement controls. On Video-MME, \method{} improves over Uniform on temporal perception and temporal reasoning but loses accuracy on attribute perception.

\subsection{Spatial and temporal budget allocation}
\label{sec:app_budget}
\begin{table*}[!t]
\caption{\textbf{Budget allocation and gaze placement.} Video QA accuracy (\%) across five acquisition settings. The Tokens column sums LLM visual tokens over distinct clips and reports the total relative to 64 patches per frame pair at 0.6\,s intervals. Small numbers give Center minus \method{} in percentage points. Bold marks the best accuracy within each setting.}
\label{tab:app_budget}
\centering
\begingroup
\supptablestyle
\setlength{\tabcolsep}{1.45pt}
\setlength{\tilewidth}{44.5pt}
\begin{tabularx}{\textwidth}{lccc*{8}{Y}}
\toprule
\rlap{Method}\hphantom{\tabhead{Center\\\method{}}} & \multicolumn{3}{c}{Visual budget} & \multicolumn{3}{c}{Visual perception~$\uparrow$} & \multicolumn{3}{c}{Motion \& temporal reasoning~$\uparrow$} & \multicolumn{2}{c}{General video QA~$\uparrow$}\\
\cmidrule(l{1.45pt}r{1.45pt}){2-4}\cmidrule(l{1.45pt}r{1.45pt}){5-7}\cmidrule(l{1.45pt}r{1.45pt}){8-10}\cmidrule(l{1.45pt}r{1.45pt}){11-12}
 & \suppcolhead{Patches} & \suppcolhead{Interval (s)} & \suppcolhead{Tokens} & \suppcolhead{HRVideoBench} & \suppcolhead{MME-VideoOCR} & \suppcolhead{Perception Test} & \suppcolhead{TOMATO} & \suppcolhead{MotionBench} & \suppcolhead{TempCompass} & \suppcolhead{NExT-QA} & \suppcolhead{Video-MME}\\
\midrule
Center & \makebox[2em][r]{128} & 1.2 & 1.09$\times$ & \mbox{\dzero{\textbf{51.00}}} & \mbox{\dpos{50.48}{0.55}} & \mbox{\dpos{68.37}{0.52}} & \mbox{\dneg{\textbf{35.04}}{0.34}} & \mbox{\dpos{56.73}{0.70}} & \mbox{\dpos{70.32}{0.19}} & \mbox{\dpos{81.45}{0.21}} & \mbox{\dpos{62.41}{1.44}}\\
\rowcolor{gazerow}
\method{} & \makebox[2em][r]{128} & 1.2 & 1.09$\times$ & \mbox{\dnone{\textbf{51.00}}} & \mbox{\dnone{\textbf{51.03}}} & \mbox{\dnone{\textbf{68.89}}} & \mbox{\dnone{34.70}} & \mbox{\dnone{\textbf{57.43}}} & \mbox{\dnone{\textbf{70.51}}} & \mbox{\dnone{\textbf{81.66}}} & \mbox{\dnone{\textbf{63.85}}}\\
\suppgroupsep
Center & \makebox[2em][r]{64} & 0.6 & 1.00$\times$ & \mbox{\dpos{49.00}{1.50}} & \mbox{\dpos{46.36}{2.95}} & \mbox{\dpos{66.79}{1.73}} & \mbox{\dpos{33.83}{0.74}} & \mbox{\dpos{55.64}{0.82}} & \mbox{\dpos{69.49}{0.76}} & \mbox{\dpos{79.16}{0.93}} & \mbox{\dpos{61.37}{0.93}}\\
\rowcolor{gazerow}
\method{} & \makebox[2em][r]{64} & 0.6 & 1.00$\times$ & \mbox{\dnone{\textbf{50.50}}} & \mbox{\dnone{\textbf{49.31}}} & \mbox{\dnone{\textbf{68.53}}} & \mbox{\dnone{\textbf{34.57}}} & \mbox{\dnone{\textbf{56.46}}} & \mbox{\dnone{\textbf{70.25}}} & \mbox{\dnone{\textbf{80.09}}} & \mbox{\dnone{\textbf{62.30}}}\\
\suppgroupsep
Center & \makebox[2em][r]{32} & 0.3 & 1.03$\times$ & \mbox{\dpos{45.50}{2.00}} & \mbox{\dpos{43.89}{1.24}} & \mbox{\dpos{63.64}{1.19}} & \mbox{\dpos{30.53}{1.75}} & \mbox{\dpos{54.44}{0.45}} & \mbox{\dpos{67.41}{0.76}} & \mbox{\dpos{75.58}{1.32}} & \mbox{\dpos{58.74}{0.96}}\\
\rowcolor{gazerow}
\method{} & \makebox[2em][r]{32} & 0.3 & 1.03$\times$ & \mbox{\dnone{\textbf{47.50}}} & \mbox{\dnone{\textbf{45.12}}} & \mbox{\dnone{\textbf{64.83}}} & \mbox{\dnone{\textbf{32.28}}} & \mbox{\dnone{\textbf{54.89}}} & \mbox{\dnone{\textbf{68.16}}} & \mbox{\dnone{\textbf{76.90}}} & \mbox{\dnone{\textbf{59.70}}}\\
\suppgroupsep
Center & \makebox[2em][r]{64} & 0.3 & 1.99$\times$ & \mbox{\dneg{\textbf{50.50}}{1.50}} & \mbox{\dpos{47.87}{1.99}} & \mbox{\dpos{67.85}{1.07}} & \mbox{\dpos{32.21}{1.75}} & \mbox{\dpos{56.29}{0.22}} & \mbox{\dpos{71.08}{0.06}} & \mbox{\dpos{79.97}{1.03}} & \mbox{\dpos{62.74}{1.30}}\\
\rowcolor{gazerow}
\method{} & \makebox[2em][r]{64} & 0.3 & 1.99$\times$ & \mbox{\dnone{49.00}} & \mbox{\dnone{\textbf{49.86}}} & \mbox{\dnone{\textbf{68.91}}} & \mbox{\dnone{\textbf{33.96}}} & \mbox{\dnone{\textbf{56.51}}} & \mbox{\dnone{\textbf{71.14}}} & \mbox{\dnone{\textbf{81.00}}} & \mbox{\dnone{\textbf{64.04}}}\\
\suppgroupsep
Center & \makebox[2em][r]{128} & 0.3 & 4.26$\times$ & \mbox{\dpos{49.00}{2.00}} & \mbox{\dpos{53.71}{2.34}} & \mbox{\dpos{70.68}{1.07}} & \mbox{\dpos{34.77}{0.20}} & \mbox{\dpos{57.53}{0.82}} & \mbox{\dneg{\textbf{72.59}}{0.32}} & \mbox{\dpos{82.71}{0.57}} & \mbox{\dpos{67.11}{0.63}}\\
\rowcolor{gazerow}
\method{} & \makebox[2em][r]{128} & 0.3 & 4.26$\times$ & \mbox{\dnone{\textbf{51.00}}} & \mbox{\dnone{\textbf{56.04}}} & \mbox{\dnone{\textbf{71.75}}} & \mbox{\dnone{\textbf{34.97}}} & \mbox{\dnone{\textbf{58.35}}} & \mbox{\dnone{72.28}} & \mbox{\dnone{\textbf{83.28}}} & \mbox{\dnone{\textbf{67.74}}}\\
\bottomrule
\end{tabularx}
\endgroup
\end{table*}

\begin{table*}[!t]
\caption{\textbf{Predictor and warp-strength variants of \method{}.} Entries report video QA accuracy (\%) with the same adapted visual encoder and visual budget. Small numbers give each variant minus the default configuration in percentage points. Bold marks the highest accuracy in each column, including ties.}
\label{tab:app_variants}
\centering
\begingroup
\supptablestyle
\setlength{\tabcolsep}{1.45pt}
\setlength{\tilewidth}{44.5pt}
\begin{tabularx}{\textwidth}{>{\raggedright\arraybackslash}p{98pt}*{8}{Y}}
\toprule
\suppbenchmarkhead[Configuration]
\midrule
$\alpha=0.43$, trajectory replay & \mbox{\dpos{48.50}{2.00}} & \mbox{\dpos{46.84}{2.47}} & \mbox{\dpos{68.42}{0.10}} & \mbox{\dpos{34.16}{0.40}} & \mbox{\dneg{56.58}{0.12}} & \mbox{\dpos{69.75}{0.51}} & \mbox{\dpos{79.83}{0.26}} & \mbox{\dzero{\textbf{62.30}}}\\
$\alpha=0.60$, default predictor & \mbox{\dpos{48.50}{2.00}} & \mbox{\dpos{48.70}{0.62}} & \mbox{\dpos{68.12}{0.41}} & \mbox{\dneg{34.70}{0.13}} & \mbox{\dneg{\textbf{57.48}}{1.02}} & \mbox{\dzero{\textbf{70.25}}} & \mbox{\dpos{79.80}{0.29}} & \mbox{\dpos{62.22}{0.07}}\\
$\alpha=0.60$, retrained predictor & \mbox{\dpos{47.00}{3.50}} & \mbox{\dpos{47.53}{1.79}} & \mbox{\dpos{68.09}{0.43}} & \mbox{\dneg{\textbf{34.91}}{0.34}} & \mbox{\dneg{56.93}{0.47}} & \mbox{\dpos{70.06}{0.19}} & \mbox{\dpos{79.52}{0.57}} & \mbox{\dpos{62.07}{0.22}}\\
\suppgroupsep
\rowcolor{gazerow}
Default ($\alpha=0.43$) & \mbox{\dnone{\textbf{50.50}}} & \mbox{\dnone{\textbf{49.31}}} & \mbox{\dnone{\textbf{68.53}}} & \mbox{\dnone{34.57}} & \mbox{\dnone{56.46}} & \mbox{\dnone{\textbf{70.25}}} & \mbox{\dnone{\textbf{80.09}}} & \mbox{\dnone{\textbf{62.30}}}\\
\bottomrule
\end{tabularx}
\endgroup
\end{table*}

\runinheading{Settings and transfer.}
\Cref{tab:app_budget} reports the accuracies behind \cref{fig:exp_frontier}, with a matched Center control at every setting. The nominal interval between frames is half the pair interval. At frame intervals of 0.6, 0.3, and 0.15\,s, we cap each clip at 128, 256, and 512 frames, respectively.

The visual encoder and gaze predictor were trained at 64 patches per frame pair and a 0.6\,s pair interval. We reuse both sets of weights at every evaluation budget, predicting gaze online at $\alpha=0.43$ in episodes of up to 16 pairs. Changing the budget affects both the observations retained for QA and the evidence used to choose subsequent gaze points.

\runinheading{Nominal rate and actual tokens.}
For a nominal patch count $N_0$ and pair interval $\Delta$, the nominal LLM visual-token rate is $N_0/(4\Delta)$. The first three settings share this rate, approximately 26.7 tokens per second. Actual token counts also depend on dimension rounding, the available source frames, tail pairs, and frame caps. After fitting the output grid to each clip, a pair yields 32.3, 15.1, and 7.8 tokens on average at the nominal 128-, 64-, and 32-patch budgets. Relative to the default pair interval, the clips contain 0.51 and 1.99 times as many pairs at 1.2 and 0.3\,s.

For \cref{tab:app_budget} we sum actual LLM visual tokens over the 12,993 evaluation clips, counting each clip once because its representation is shared across questions. At the matched nominal rate, the 128-, 64-, and 32-patch allocations use $1.09\times$, $1.00\times$, and $1.03\times$ the default total, respectively. Across individual benchmarks, the corresponding ratios to default range from $1.06$ to $1.13$ for 128 patches and from $0.91$ to $1.06$ for 32 patches. Within each allocation, Center and \method{} encode identical frame pairs on the same output grid and produce exactly the same number of tokens per clip.

\runinheading{Allocation and placement.}
Among the three settings with the same nominal rate, allocating more patches to fewer frame pairs improves accuracy on all eight benchmarks. At a fixed 0.3\,s pair interval, increasing the budget from 32 to 64 and then to 128 patches also improves all eight benchmarks at both steps. With 128 patches per pair, shortening the interval from 1.2 to 0.3\,s improves seven benchmarks and ties on HRVideoBench. Together these comparisons favor preserving detail per observation under a constrained token rate and adding observations when more tokens are available.

Learned gaze exceeds Center in 36 of 40 benchmark--budget comparisons, including 28 of 32 outside the training setting. The remaining comparisons comprise one tie and three losses. The predictor scores above Center at every setting on MME-VideoOCR, Perception Test, MotionBench, NExT-QA, and Video-MME. At the training token rate, 128 patches every 1.2\,s yield the highest accuracy yet the smallest mean gain over Center, 0.41 points. The other four allocations yield mean gains of 0.74 to 1.30 points. Preserving more detail per pair can thus raise overall accuracy even when the additional gain from choosing its location is small.

\subsection{Predictor and warp-strength variants}
\label{sec:app_variants}

\Cref{tab:app_variants} tests how trajectory replay and a stronger warp affect accuracy relative to the default configuration.

\runinheading{Replaying the preliminary predictor.}
We replay the preliminary predictor's trajectories on the benchmark clips at $\alpha=0.43$, starting each episode at the image center. As described in \cref{sec:app_training}, the preliminary predictor learns from the teacher's top target using features from the pretrained encoder. The final predictor learns from ranked targets using features from the adapted encoder. Both policies use the final adapted encoder to answer questions. Replacing the stored trajectories with the final predictor's online choices improves accuracy on six benchmarks, with the largest gain on MME-VideoOCR and a mean gain of 0.70 percentage points.

\runinheading{Warp strength.}
We increase the warp strength from $\alpha=0.43$ to $0.60$, both values used in visual-encoder training. A stronger warp assigns more samples near gaze and fewer to the periphery. With the default predictor, the change raises accuracy by 1.02 points on MotionBench, lowers it by 2.00 points on HRVideoBench, and changes it by less than one point on each of the other six benchmarks. Retraining the predictor at $\alpha=0.60$ yields a benchmark mean 0.74 points below the default. Concentrating more samples around the predicted gaze point thus offers no consistent advantage at this budget.

\subsection{Results with a 4B model}
\label{sec:app_4b}
\begin{table*}[!t]
\caption{\textbf{Results with Qwen3-VL-4B.} Video QA accuracy (\%) at the default visual budget. Uniform uses the original pretrained weights. Center, Random, and \method{} share the adapted visual encoder and warp. Bold marks the best accuracy on each benchmark.}
\label{tab:app_qwen4b}
\centering
\begingroup
\supptablestyle
\setlength{\tabcolsep}{1.45pt}
\begin{tabularx}{\textwidth}{p{92pt}*{8}{Y}}
\toprule
\suppbenchmarkhead
\midrule
Uniform & 47.00 & 43.06 & 59.60 & 28.77 & 51.73 & \textbf{68.29} & 75.54 & 60.48\\
Center & 47.50 & 43.06 & 65.02 & 32.14 & 56.21 & 67.34 & 78.11 & 60.15\\
Random & 46.50 & 42.93 & 65.71 & 32.01 & 55.99 & 66.84 & 77.86 & 60.19\\
\suppgroupsep
\rowcolor{gazerow}
\method{} (Ours) & \textbf{48.00} & \textbf{43.75} & \textbf{66.77} & \textbf{33.69} & \textbf{56.29} & 67.34 & \textbf{78.81} & \textbf{60.59}\\
\bottomrule
\end{tabularx}
\endgroup
\end{table*}

\begin{table*}[!t]
\caption{\textbf{Single-frame and paired observations.} Video QA accuracy (\%) with Qwen3-VL-4B at the same frame schedule and LLM visual-token budget. Within each format, Center, Random, and \method{} share the adapted visual encoder and warp. Bold marks the best accuracy within each format.}
\label{tab:app_observation}
\centering
\begingroup
\supptablestyle
\setlength{\tabcolsep}{1.45pt}
\begin{tabularx}{\textwidth}{p{92pt}*{8}{Y}}
\toprule
\suppbenchmarkhead
\midrule
\multicolumn{9}{l}{\textit{Paired observations, pair-specific targets}}\\
Center & 47.50 & 43.06 & 65.02 & 32.14 & 56.21 & \textbf{67.34} & 78.11 & 60.15\\
Random & 46.50 & 42.93 & 65.71 & 32.01 & 55.99 & 66.84 & 77.86 & 60.19\\
\rowcolor{gazerow}
\method{} (Ours) & \textbf{48.00} & \textbf{43.75} & \textbf{66.77} & \textbf{33.69} & \textbf{56.29} & \textbf{67.34} & \textbf{78.81} & \textbf{60.59}\\
\suppgroupsep
\multicolumn{9}{l}{\textit{Repeated first frame, single-frame targets}}\\
Center & 49.50 & 44.71 & 65.46 & 31.87 & 55.89 & 67.34 & 78.37 & 60.15\\
Random & \textbf{50.50} & 44.99 & 65.33 & 31.74 & 55.54 & \textbf{67.59} & 78.42 & 60.63\\
\rowcolor{gazerow}
\method{} (Ours) & 50.00 & \textbf{45.19} & \textbf{66.42} & \textbf{32.28} & \textbf{55.91} & 67.47 & \textbf{78.94} & \textbf{60.74}\\
\bottomrule
\end{tabularx}
\endgroup
\end{table*}

\runinheading{Matched training and evaluation.}
We also train \method{} with Qwen3-VL-4B-Instruct using the two-stage procedure and the default acquisition settings. The language model remains frozen. We retain the feature taps at blocks 14 and 8, adapting the predictor's input projection to the concatenated 2,048-dimensional features. Evaluation uses the same 39,141 questions, a nominal budget of 64 patches and 16 LLM visual tokens per frame pair, and $\alpha=0.43$. Center and Random share the 4B adapted visual encoder and warp with \method{}; Uniform uses the original pretrained weights, as in the main comparison.

\runinheading{Results.}
In \cref{tab:app_qwen4b}, \method{} exceeds pretrained Uniform on seven benchmarks, with TempCompass the exception. With the adapted encoder and warp fixed, it scores higher than Center on seven benchmarks and ties on TempCompass, and exceeds Random on all eight. On Perception Test, it improves over Center and Random by 1.75 and 1.06 percentage points, respectively. These controlled comparisons extend the benefit of learned placement to a second model size in the Qwen3-VL family.

\subsection{Single-frame and paired observations}
\label{sec:app_observation}

\runinheading{Observation format.}
Both 4B models use Qwen3-VL's two-frame input format. For each retained pair $(I_{t,1},I_{t,2})$, the paired model encodes both frames. The repeated-frame model receives $(I_{t,1},I_{t,1})$ throughout training and evaluation. It keeps the second frame's timestamp, the output grid, and the episode boundaries. The two models therefore receive the same number of observations and produce the same number of LLM visual tokens per clip. Only the paired input can show a change between the two frames of an observation.

\runinheading{Matched training.}
We train a visual encoder and gaze predictor for each format from the same pretrained 4B backbone. The two runs share the two-stage schedule, frozen language model, video QA examples, and stored trajectories used to adapt the encoder. Predictor training uses the same videos, held-out split, labeled decisions, and episode windows. The paired model learns from the pair-specific priorities in each teacher response. The repeated-frame model uses the single-frame priorities from that response. The teacher saw the same frame history when assigning both sets of priorities. Within each format, Center and Random use the same adapted encoder, warp, and frame schedule as \method{}.

\runinheading{Results.}
With one distinct frame per observation, \method{} scores higher than Center on all eight benchmarks and higher than Random on six in \cref{tab:app_observation}. The predictor still receives a sequence of different views over time. These results show that learned placement can use that sequence even when each individual observation contains a single distinct frame.

Across the two independently trained formats, all three placement policies score higher on MME-VideoOCR with repeated frames and on TOMATO and MotionBench with paired frames. The same ordering for Center and Random shows that these task-dependent differences also arise when gaze is chosen independently of the acquired views.

\section{Gaze Analysis}
\label{sec:app_gaze_analysis}

\subsection{Autonomous gaze trajectories}
\label{sec:app_trajectories}

\Cref{fig:exp_gaze} shows five clips from HRVideoBench, MotionBench, Video-MME, and TOMATO. We run the predictor online with greedy decoding at $\alpha=0.43$, using the default budget and centered episode starts. Each displayed image is the first frame of a pair. Its grid shows where the encoder sampled, and its curve connects consecutive gaze points.

To draw each curve, we estimate a homography from the previous displayed frame to the current one using ORB matches and RANSAC. In normalized image coordinates, we measure the mean displacement of the four corners as a fraction of the unit square's diagonal. Below 1\% we draw the previous point at its original coordinates. From 1\% through 5\% we map it into the current frame. Above 5\%, or when registration fails, we omit the previous point. This registration is applied only to the displayed trajectory.

A long saccade moves fine sampling to another part of the scene. A revisit samples that region again after its appearance may have changed. The earlier and later views both remain in the video representation, so the same location can contribute evidence from different moments. Shorter shifts keep nearby regions in fine view across successive observations.

We add teacher targets after generating the trajectories to show alternative locations for the same prediction step. After the centered start of each episode, the predictor chooses gaze from its own acquired views.

\subsection{Answer-recovery diagnostic}
\label{sec:app_rplus}

The trajectories show how gaze redistributes detail over time. We next test whether changing its location can recover a correct answer while the frames, encoder, and sparse budget stay fixed.

\runinheading{Data and selection.}
We construct the diagnostic from the ViCaS portion of ST-Evidence-Instruct~\cite{wang2026evidence}. For each question, the dataset supplies answer options, evidence-track identifiers, and model-generated temporal intervals. The corresponding ViCaS instance masks~\cite{athar2025vicas} give the positions of those tracks. The pool contains 66,364 questions about 9,758 ViCaS training videos outside the QA corpus used to adapt the visual encoder. For screening, we evaluate the same adapted encoder and frozen language model on two uniform grids. The dense and sparse settings use 256 and 64 nominal patches per frame pair, respectively, yielding 64 and 16 nominal LLM visual tokens. The dense setting answers 3,890 questions correctly that the sparse setting misses.

We shuffle the candidates and retain the first 2,000 with decodable inputs, usable annotations, and at least three eligible evidence pairs. A pair is eligible if it follows the centered episode start, its second-frame timestamp falls inside an evidence interval for the question, and at least one of its decoded frame indices has a nonempty mask for an indicated track. The selected questions come from 1,735 source videos. For each placement policy, answer recovery is the fraction of these 2,000 questions that it answers correctly at the sparse budget.

\begin{table}[t]
\caption{\textbf{Answer recovery at a fixed visual budget.} Accuracy is the percentage of the 2,000 selected questions recovered. On and Off use question-specific evidence.}
\label{tab:app_rplus}
\centering
\begingroup
\supptablestyle
\begin{tabularx}{\columnwidth}{@{}Xrr@{}}
\toprule
Placement & Recovered & Accuracy (\%)~$\uparrow$\\
\midrule
\multicolumn{3}{@{}l}{\textit{Question-independent}}\\
Random & 733 & 36.65\\
Center & 799 & 39.95\\
\rowcolor{gazerow}
\method{} & 823 & 41.15\\
\suppgroupsep
\multicolumn{3}{@{}l}{\textit{Evidence-guided}}\\
Off & 699 & 34.95\\
On & 918 & 45.90\\
\bottomrule
\end{tabularx}
\endgroup
\end{table}

\runinheading{Placement conditions.}
The five conditions, \method{}, Random, Center, On, and Off, share the adapted visual encoder, frozen language model, warp strength $\alpha=0.43$, radius parameter $r=0.10$, nominal budget of 64 patches and 16 LLM visual tokens per pair, frame schedule, and centered episode starts. \method{} predicts gaze online, resetting its state at each episode boundary. Random draws each subsequent gaze point uniformly over the frame, and Center keeps gaze at $(0.5,0.5)$. These three acquisition policies receive neither questions nor evidence annotations.

\runinheading{Evidence alignment.}
On and Off use the question-specific tracks and temporal intervals to construct their gaze points. ViCaS uses SAM2 to propagate manually annotated masks from 1\,fps to 30\,fps. For a frame decoded at $d$ seconds, we use mask index $\operatorname{round}(30d)$, clipped to the last available index. Interval membership is determined by the second frame's timestamp. Keeping the 2,000 selected questions fixed under this timestamp alignment leaves a small number of interval pairs without a nonempty mask, which use the shared fallback described below.

\runinheading{On and Off construction.}
For each available evidence track, On averages its available mask centroids at the two frame times. It chooses the resulting point closest to its previous gaze point, breaking ties by track identifier. If only one frame has a valid mask for a track, that frame supplies its centroid.

Off draws both coordinates uniformly from $[0.02,0.98]$. A candidate must be at least 0.30 away in normalized Euclidean distance from both the On point and every evidence-track centroid in the first frame. We reject candidates inside the union of the first frame's evidence masks after dilating it by approximately 3\% of the image diagonal. We try up to 300 candidates at each distance threshold, relaxing it to 0.25 and then 0.20 if needed. If none qualifies, we reflect the On point about the image center and clip each coordinate to $[0.05,0.95]$.

On and Off start each episode at the center, use centered gaze outside the evidence intervals, and share a fallback location for any pair whose evidence interval has no aligned mask. For pairs with aligned masks, both conditions still encode the full frame. Changing the gaze point changes the resolution assigned to the evidence in those frames.

\runinheading{Results and interpretation.}
Because the 2,000 questions are selected where sparse uniform sampling misses the answer, resampling changes and centered views outside the evidence intervals can already flip borderline predictions, giving non-zero recovery for Off and Random. Comparing matched warped policies on this fixed set isolates the effect of gaze location. On recovers 918 answers and Off recovers 699 at the same sparse budget in \cref{tab:app_rplus}, a net difference of 219 answers, or 10.95 percentage points, from assigning finer sampling near the indicated evidence in the same observed frames. Without the question or its evidence annotations, \method{} recovers 823 answers, or 90 more than Random and 24 more than Center, for gains of 4.50 and 1.20 points, respectively.

\runinheading{Qualitative examples.}
We selected the examples in \cref{fig:exp_estimate} from the 164 questions that \method{} recovers and both Center and Random miss. These examples illustrate gains on individual questions. The net gains in \cref{tab:app_rplus} include all 2,000 questions and count disagreements in both directions. The insets map each sampled view back to the same source-image region within an example. We report local linear sampling density relative to uniform sampling on the same output grid as
\begin{equation}
 m=\left(\frac{a_{\mathrm U}}{a}\right)^{1/2},
\end{equation}
where $a$ and $a_{\mathrm U}$ are the source areas covered by one output pixel at the inset center under the displayed warp and the uniform grid, respectively. A value above one indicates finer local sampling at the same total patch budget.

\end{document}